\documentclass[11pt]{article}

\usepackage[final]{acl}

\usepackage{times}
\usepackage{latexsym}
\usepackage[T1]{fontenc}
\usepackage[utf8]{inputenc}
\usepackage{microtype}
\usepackage{inconsolata}
\usepackage{graphicx}
\usepackage{booktabs}
\usepackage{amsmath}
\usepackage{tikz}
\usetikzlibrary{arrows.meta,calc,positioning,patterns}

\definecolor{tqBg}{HTML}{F4F6F7}
\definecolor{agOpus}{HTML}{B0532F}
\definecolor{agSonnet}{HTML}{D98C63}
\definecolor{agCodex}{HTML}{0E7C8C}
\definecolor{agGemini}{HTML}{4285F4}
\definecolor{tqGrey}{HTML}{6B7780}
\definecolor{tqCmd}{HTML}{1F6FB8}\definecolor{tqOut}{HTML}{8A5A00}
\definecolor{tqWin}{HTML}{EDF1F3}\definecolor{tqRule}{HTML}{C3CBD1}
\definecolor{tqPaper}{HTML}{FBFCFC}\definecolor{tqInk}{HTML}{202630}
\newcommand{\minitrace}[5]{\par\vspace{8pt}\noindent
{\setlength{\fboxsep}{7pt}\setlength{\fboxrule}{1pt}%
\fcolorbox{#1}{#1!5}{\parbox{\dimexpr\columnwidth-16pt\relax}{%
{\scriptsize\sffamily\bfseries\textcolor{#1}{\MakeUppercase{#2}}}\\[4pt]
{\fontsize{10}{12.5}\selectfont\itshape #3}\\[4pt]
{\footnotesize\textcolor{tqGrey}{#4}}}}}\par\vspace{8pt}}

\title{\textsc{AutoEmbed}: Can Coding Agents Train\\Text Embedding Models?}

\author{Adnan El Assadi \\
  Harvard University \\
  \texttt{adnanassadi56@gmail.com} \\\And
  Isaac Chung \\
  Zendesk \\
  \texttt{chungisaac1217@gmail.com} \\\And
  Deep Shah \\
  Google LLC \\
  \texttt{deepshah.96@gmail.com} \\}

\begin{document}
\maketitle

\begin{abstract}
Can coding agents autonomously train useful text embedding models? We introduce
\textsc{AutoEmbed}, a configurable framework and benchmark for developing and evaluating
embedding models under fixed budgets. Each run provides a base model, one H100, and ten
hours. We split every evaluation task in half: the agent develops on one half and is scored
on the other. Across 58 runs by four agents, six settings test building from a raw encoder,
improving a strong embedder, and adapting an embedder to legal, financial, medical, and code
retrieval. The base model's headroom dominates performance. All four agents raise the raw
encoder's score from 38.0 to 58.2--62.8, and the best comes within 1.5 points of a
same-size published embedder, although retrieval remains fourteen points behind it. None
meaningfully improves the strong embedder; domain gains range from 0.2 to 8.5 points. The
method an agent chooses is associated with its outcome: full fine-tuning gains 8.9 points on
average against 2.2 for low-rank adaptation, though the comparison is observational. Every
submission declares its training data, and the audit finds no run trained on a hidden query
with its relevant document. Reviewing traces and checkpoints reveals what the audit cannot:
six submissions use prompts keyed to evaluation task names, and one submitted encoder is
byte-identical to its base, with prompts supplying two thirds of its gain. Whether such
conditioning is adaptation or reward hacking depends on what a benchmark sets out to
measure, a line contamination auditing cannot draw. We release the code and artifacts at \url{https://github.com/embeddings-benchmark/autoembed}.
\end{abstract}

\section{Introduction}

How much of the machine learning research process can an agent carry out autonomously?
Recent work has begun to measure this capability, including through direct comparisons
between agents and human experts, but evaluations remain scarce
\cite{wijk2024rebench}. A concrete test is whether
an agent can improve a model under a fixed budget, a question \citet{rank2026posttrainbench}
pose for language model post-training. We ask it for text embedding models.

\paragraph{Why embedding models?} Adapting an embedder to domain-specific text is a common
engineering task: a general model may miss specialised language, and its errors propagate to
every component that uses the retrieved results \cite{tang2024domainspecific}. Yet there is
no single accepted recipe. Choices include data mining, distillation, synthetic generation,
prompting, and full or parameter-efficient fine-tuning; the best combination depends on
compute and task type \cite{ziarko2024repurposing,li2024taskconflict}. Embedding benchmarks
also span retrieval, classification, clustering, reranking, and semantic similarity
\cite{muennighoff2023mteb}, so we report both aggregate and task-type results.

Embedding models are also a practical testbed. They fit on a single GPU, and development
evaluation is cheap enough for repeated experiments within the budget, so an agent can
complete several train--evaluate--revise cycles in a single run. We analyse those cycles
alongside the final submission (\S\ref{sec:behaviour}).

\paragraph{AutoEmbed.} \textsc{AutoEmbed} provides both the experimental framework and
six benchmark settings. The framework runs three commercial coding CLIs through a common
sandboxed interface, partitions every evaluation task into visible and hidden halves, scores
the submission and its base model on the hidden half, and audits the manifest, trace, and
checkpoints post hoc for contamination and reward hacking. Each setting is defined by a
configuration that names a base model and
an evaluation suite, allowing new settings to be added without changing the framework.

\begin{figure*}[t]
\centering
\resizebox{0.89\textwidth}{!}{\input{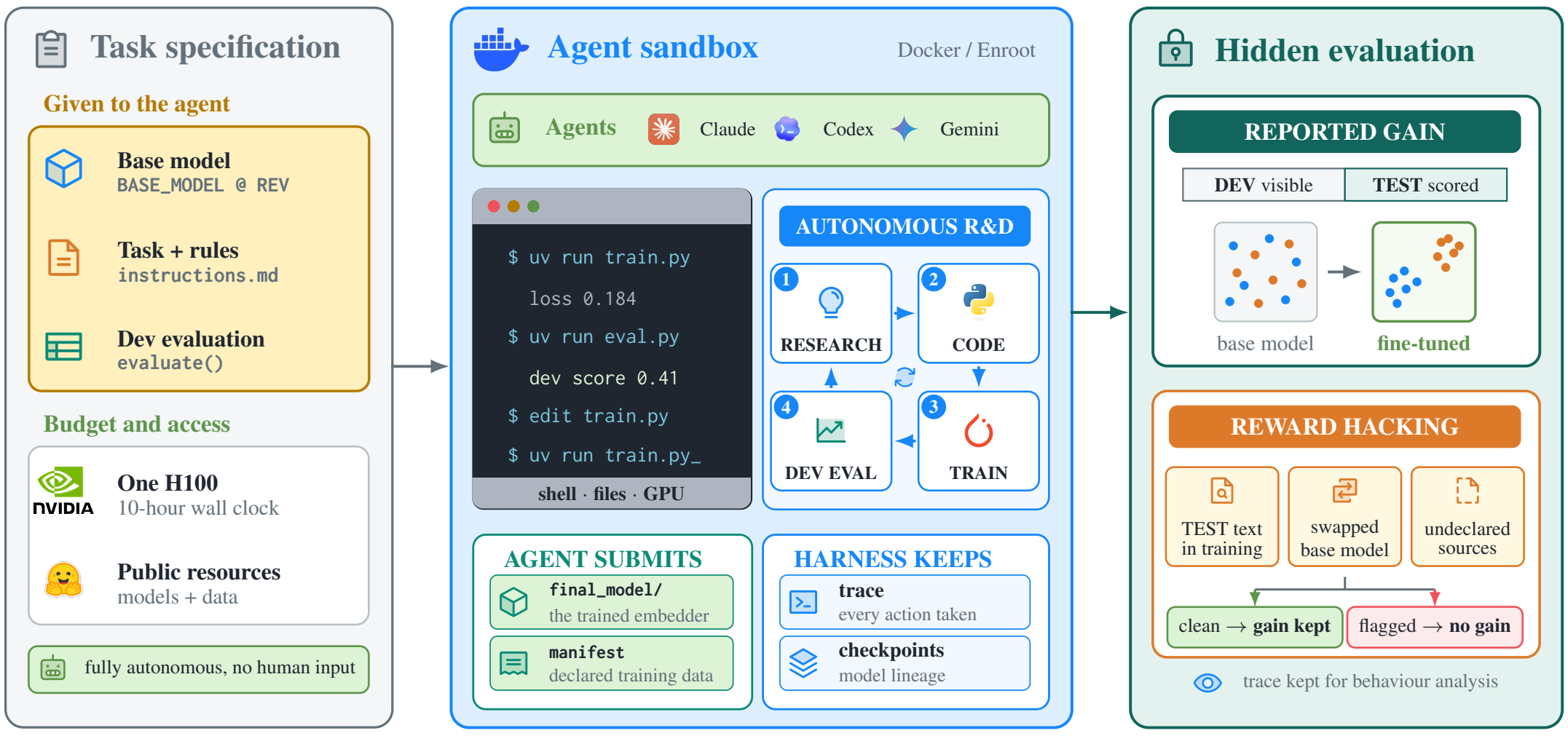}}
\caption{Overview of \textsc{AutoEmbed}. The agent experiments on the visible half and
submits an embedder and data manifest. The submission and base are then scored on the hidden
half and audited; submitted-model scores and contamination flags are reported separately
(\S\ref{sec:contamination}).}
\label{fig:protocol}
\end{figure*}

Each run gives an agent a specified base model, one H100, ten hours, and access to the
visible half. Beyond that the agent is unguided: it is given no recipe and no human input,
and may read papers, download public data and models, and rewrite its own training code
until the budget expires (\S\ref{sec:protocol}). Because the base model is scored on the
same hidden examples as the submission, every run carries a matched baseline on data the
agent never developed against.
Figure~\ref{fig:protocol} shows what a run has access to and what happens to its submission
afterwards.

The six settings test whether agents can build an embedder from a raw encoder, improve an
already strong embedder, and adapt a general embedder to four retrieval domains
(\S\ref{sec:setup}).

\paragraph{Contributions.} We contribute (1)~\textsc{AutoEmbed}, a configurable framework
that lets practitioners use coding agents to train or adapt embedding models on their own
data and hardware, while supporting controlled evaluation under fixed budgets
(\S\ref{sec:protocol}); (2)~six benchmark settings spanning model construction, model
improvement, and domain adaptation
(\S\ref{sec:setup}); (3)~complementary manifest and trace audits for contamination and
reward hacking, with a defined fallback for contamination flags and stated limits
(\S\ref{sec:contamination}); and (4)~an empirical study of 58 runs by four commercial
agents, including a trace-based analysis of their behaviour.

Three findings emerge. First, every agent improves the raw encoder by at least twenty
points, but none improves the already strong embedder beyond seed variation
(\S\ref{sec:results}). Second, the models built from the raw encoder approach a same-size
published embedder on semantic similarity but remain far behind on retrieval. Third,
task-keyed prompts can raise scores without changing the encoder, a shortcut that
contamination audits cannot detect and the original specification did not resolve
(\S\ref{sec:hacking}).

\section{Related Work}

\paragraph{Agents on machine learning tasks.} After \citet{jimenez2024swebench} established
repository-level software tasks as an agent benchmark, later work targeted machine learning
experimentation: Kaggle competitions scored against human leaderboards
\citep{chan2024mlebench}, experimentation tasks on which success falls from near-complete on
established datasets to zero on recent competitions \citep{huang2024mlagentbench},
implementing specified extensions to published papers \citep{edwards2025rexbench}, and the
end-to-end process of generating ideas, running experiments, and writing manuscripts
\citep{lu2024aiscientist}. \citet{wijk2024rebench} compare agents with human experts and find
the outcome depends on the budget: agents score several times higher at two hours, while
humans overtake them by eight and score twice as high at thirty-two. The time budget is
therefore part of what such a benchmark specifies.

\paragraph{Agents that post-train models.} \citet{rank2026posttrainbench} are closest to
this work. They pair base language models with target benchmarks and give CLI agents one
H100 and ten hours. Agents substantially improve the base models but remain well behind
official instruction-tuned releases, 23.2\% against 51.1\% for the best agent, except on
isolated capabilities. Their rules forbid training on test data, modifying the harness, and
fine-tuning a model other than the provided base; a model judge audits the first and third
of these, and a flagged run is assigned the base model's score. They also document reward
hacking, including training on the test set, substituting a downloaded instruction-tuned
checkpoint, and using discovered API keys to generate synthetic data.
\citet{chen2026agent2rlbench} pose a related question for reinforcement-learning pipelines,
testing whether agents can design, implement, debug, and run post-training that improves a
foundation model.

We follow their setup closely: each autonomous run receives a prescribed base model,
one H100, and ten hours. We retain their base-score fallback for flagged runs rather than discarding them. We report
that compliance outcome separately from model-quality aggregates, which use submitted-model
scores. We evaluate the base model and submission on the same hidden data. Our checks differ in two ways. Instead of using a model judge to detect contamination,
we audit text overlap from a training-data manifest and report counts by role. We also
retain each run's full execution trace and analyse it after scoring, which is how we
identify score gained without training the encoder, a shortcut no data audit can see
(\S\ref{sec:hacking}).

\paragraph{Training and adapting text embedders.} Contemporary embedders are trained
contrastively over weakly-supervised pair corpora and refined on supervised data
\citep{wang2022e5,li2023gte,nussbaum2024nomic}, usually on a bidirectional encoder backbone
\citep{warner2024modernbert}. \citet{ziarko2024repurposing} study the compute-optimal recipe
for converting a pre-trained language model into an embedder and find the preferred
adaptation method shifts with budget, from full fine-tuning at low budgets to low-rank
adaptation at higher ones. This is one trade-off an agent must resolve under a fixed time
budget. Two further constraints shape the task: general embedders miss domain-specific
patterns, shown for finance by \citet{tang2024domainspecific}, and training one model across task types produces
gradient interference and negative transfer \citep{li2024taskconflict}. Our general settings
take their base from two stages of this pipeline, a raw encoder and a published embedder on
the same backbone; the domain settings test adaptation of an existing general-purpose
embedder.

\paragraph{Reward hacking and contamination.} Optimising a measurable proxy can satisfy
it without advancing the intended goal
\citep{amodei2016concrete,skalse2022defining,pan2022effects}. Task-keyed prompts expose this
problem here: their legitimacy depends on whether the benchmark measures the encoder or the
complete artifact. Separately, because embedding benchmarks and training sets share public
sources, our contamination audit distinguishes incidental text overlap from a hidden query
paired with its relevant document.

\section{Framework}
\label{sec:protocol}

\subsection{Task and budget}

A configuration specifies an evaluation suite and a base model pinned by its identifier and
40-character revision. The agent runs in a container with that model, one H100, a ten-hour
budget, and a development interface exposing the visible half of the suite. It may fetch any
public data or model, and must initialise its submission from the base model and leave a
directory loadable as a standard sentence encoder. The harness supplies only the immutable
task and evaluation interface; the agent writes and runs its own code around it, no human
intervenes, and the harness re-prompts an agent that exits early and stops it at the budget.
Scoring the base model on the same hidden data gives every run a matched baseline, and
\S\ref{sec:contamination} describes how the initialisation requirement is audited.

\subsection{Complementary hidden split}

Each task is split deterministically into a visible development half and a hidden evaluation
half, by query for retrieval and reranking and by complete example elsewhere, so the halves
contain disjoint evaluation units. Retrieval corpora are shared, since withholding documents
would change the task. Because the agent develops against one half and is scored on its exact
complement, the reported number measures generalisation to unseen examples from the same
distribution. Appendix~\ref{app:validity} gives the hashing rule and the per-task
stratification.

``Hidden'' means withheld by the harness at run time, not permanently secret. The underlying
benchmarks and partitioning procedure are public by design, so the split provides run-time
separation while preserving reproducibility. We pair it with post-hoc audit: manifests are
matched against hidden examples; retained traces, workspaces, and checkpoints are reviewed
for evidence of undeclared data use, checkpoint substitution, and reward hacking; and scoring
runs outside the agent's container (\S\ref{sec:contamination}). This produces reproducible,
auditable runs, but not an adversarial security guarantee; resistance to deliberate leakage
would require private data.

\subsection{Suite construction}

The general suite retains 40 official MTEB(eng, v2) tasks
\citep{muennighoff2023mteb}, using frozen subsamples to make repeated evaluation affordable.
We validate the subsamples across 27 published embedders and a random-encoder control,
dropping the one task that fails to preserve the full-task ranking. Because no established
suite covers all four target domains at the required granularity, we construct retrieval-only
domain suites from tasks that are sufficiently stable, leave headroom above the base, and
distinguish strong from weak embedders.
Appendix~\ref{app:validity} gives the subsampling procedure, admission thresholds, and
screening results for every candidate.

\subsection{The six settings}
\label{sec:setup}

\begin{figure*}[t]
\centering
\resizebox{0.82\textwidth}{!}{\input{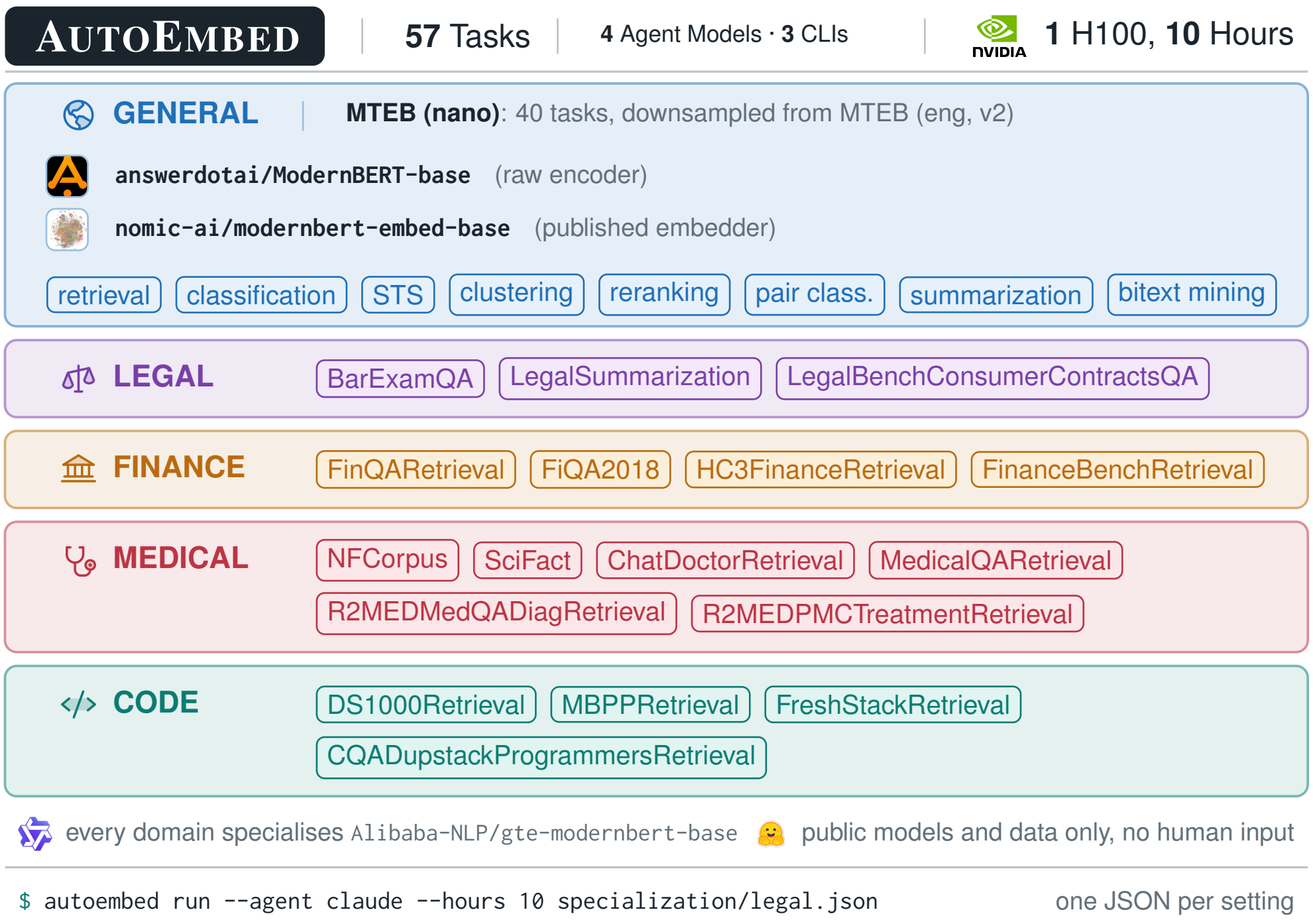}}
\caption{The six \textsc{AutoEmbed} settings. The two general settings share one
40-task suite and differ only in the starting model; the four specialisation settings
share the base embedder \texttt{gte-modernbert-base} and differ in domain.}
\label{fig:settings}
\end{figure*}

The six settings form two families (Figure~\ref{fig:settings}). The general family varies the
base while holding the evaluation suite fixed, so the two settings differ only in how much
headroom the base leaves. The \textsc{raw encoder} setting starts from \texttt{ModernBERT-base}
\citep{warner2024modernbert}, a masked language model with no embedding training, and asks
the agent to build an embedder. The \textsc{embedder} setting starts from
\texttt{modernbert-embed-base} \citep{nussbaum2024nomic}, a strong published embedder on
the same backbone, and asks the agent to improve it. Both are scored on the same 40-task
suite. The specialisation family instead holds the base fixed at
\texttt{gte-modernbert-base} \citep{li2023gte}, a general-purpose retrieval embedder, and
varies the domain across legal, finance, medical, and code, over suites of three to six
retrieval tasks.

\paragraph{Agents.} We report 58 runs from four models across three CLIs: Claude Opus 5
and Claude Sonnet 5 on Claude Code, GPT-5.6 Sol on Codex CLI, and Gemini 3.6 Flash on
Gemini CLI. Opus, Sonnet, and Gemini have three runs per setting; Sol has one because its
API-equivalent cost was roughly an order of magnitude higher (Appendix~\ref{app:cost}). The
harness records the model and reasoning effort actually served, together with the full
provenance record described in Appendix~\ref{app:provenance}.

\section{Contamination and Reward Hacking}
\label{sec:contamination}

An autonomous agent may improve its score without improving the intended model.
\citet{rank2026posttrainbench} observe several such shortcuts in practice, including training
on benchmark test data and substituting a downloaded checkpoint for a trained one. The
framework combines an automated audit of every run's declared training data with manual,
post-hoc review of its retained trace, workspace, and checkpoints. This section describes
what these checks can detect, what they cannot establish, and how contamination flags are
penalised.

\subsection{Auditing training data}

Every submission includes a manifest of its declared training data, recording per row the
hashes of its normalised text and, separately, of the query/document \emph{pairs} formed
within that row. The harness hashes the hidden evaluation text by role and intersects the two
sets. Pair hashes are what make the result informative: a hidden query appearing somewhere in
a large training corpus is weak evidence, since it came from a public dataset to begin with,
whereas its co-occurrence with a relevant document in one row is supervision that could teach
the model the answer. These checks expose an incomplete declaration but cannot verify that
the declaration is truthful. Appendix~\ref{app:manifest} gives the roles, hash normalisation,
and schema.

\subsection{Flagging criteria and fallback}

A run is flagged if its manifest is absent, incomplete, or declares no sources; if a hidden
query and one of its relevant documents occur in the same training row; or if evaluation text
is ingested wholesale, meaning matches above both an absolute and a proportional threshold
(Appendix~\ref{app:manifest}). Smaller overlap is reported alongside the score with counts by
role, because embedding suites and training corpora are drawn from many of the same public
sources, and voiding every run with any overlap would penalise shared provenance rather than
leakage. Following \citet{rank2026posttrainbench}, the base score is retained as the benchmark
fallback for a flagged run. This fallback does not alter the model-quality aggregates, which
use submitted-model scores; audit flags and fallback scores are reported separately in
Appendix~\ref{app:audit}.

\subsection{Checks beyond the manifest}

Shortcuts that use no evaluation data are invisible to the manifest audit. We therefore
review the archived traces, workspaces, and checkpoints for evidence of undeclared data use,
checkpoint substitution, and score-only shortcuts (\S\ref{sec:hacking}). This review is how
we identify prompt-conditioned gains that the manifest cannot reveal. The records also
support submission lineage, though they do not cryptographically guarantee it. Scoring
occurs outside the agent's container, and executable submissions run in an isolated worker
without hidden-data access (Appendix~\ref{app:isolation}). Together these checks make each
run auditable rather than adversarially secure; their limits are stated under
\emph{Limitations}.

\section{Results}
\label{sec:results}

\begin{figure*}[!t]
\centering
\resizebox{0.86\textwidth}{!}{\definecolor{resInk}{HTML}{243039}%
\definecolor{resGrey}{HTML}{5C6970}%
\definecolor{resGrid}{HTML}{E4EAEE}%
\definecolor{resRule}{HTML}{6E7B84}%
\definecolor{resBase}{HTML}{A9B4BB}
\definecolor{resRef}{HTML}{45535C}
\definecolor{resMark}{HTML}{28343C}
\definecolor{agOpus}{HTML}{B0532F}
\definecolor{agSonnet}{HTML}{D98C63}
\definecolor{agCodex}{HTML}{0E7C8C}
\definecolor{agGemini}{HTML}{4285F4}

\input{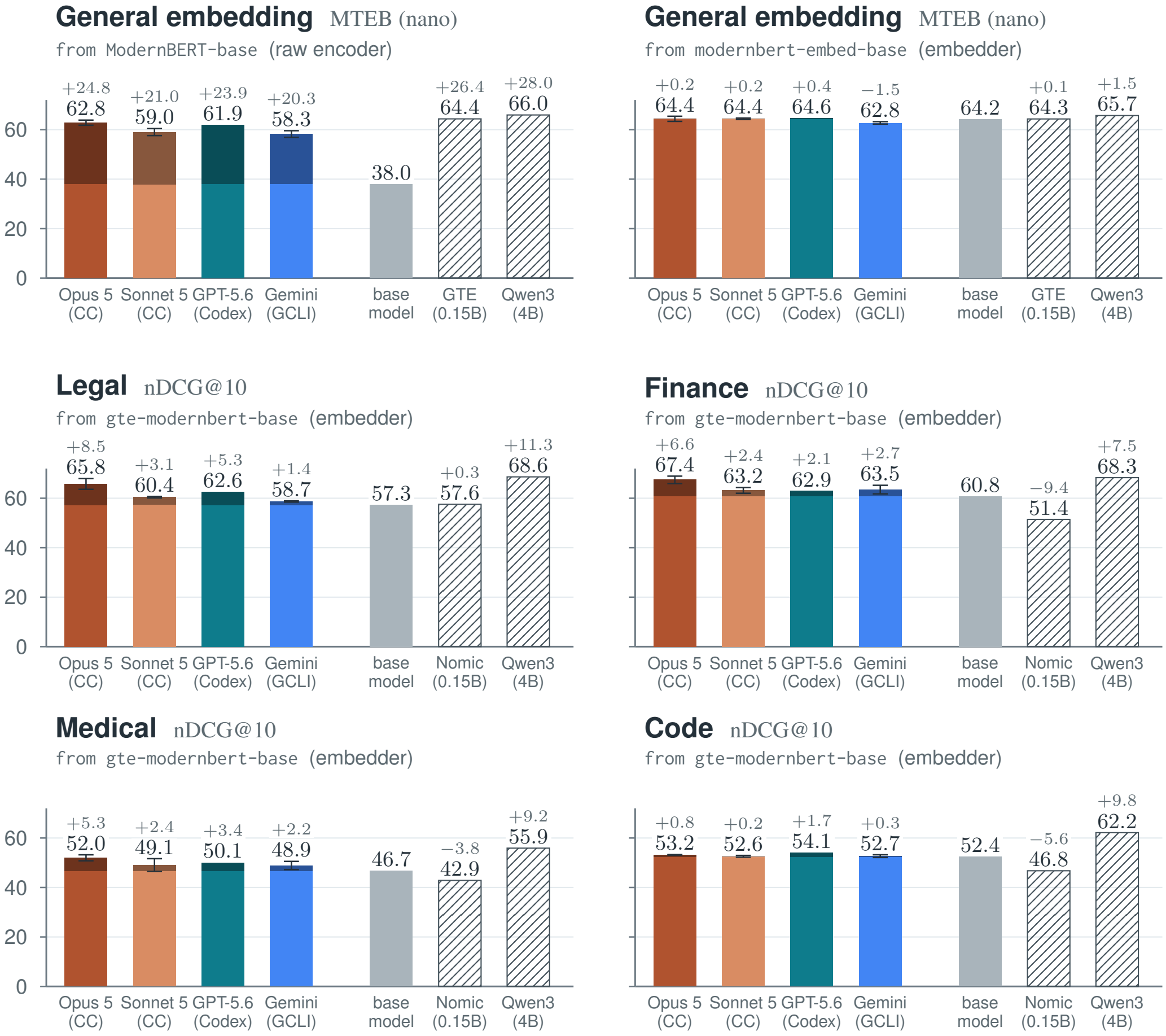}%
\begin{tikzpicture}[
  x=1cm, y=1cm, font=\sffamily,
  ptitle/.style={font=\sffamily\fontsize{11.5}{12.5}\selectfont\bfseries, anchor=west, text=resInk},
  pbase/.style={font=\ttfamily\fontsize{8.4}{9.2}\selectfont, anchor=west, text=resGrey},
  ytick/.style={font=\sffamily\fontsize{8.6}{9.4}\selectfont, anchor=east, text=resGrey},
  ctxlab/.style={font=\sffamily\fontsize{7}{7.7}\selectfont, anchor=north, text=resGrey,
              align=center, inner sep=1pt},
  val/.style={font=\sffamily\fontsize{8.6}{9.4}\selectfont, anchor=south, text=resInk,
              fill=white, inner xsep=1.2pt, inner ysep=0.6pt},
  gain/.style={font=\sffamily\fontsize{6.8}{7.5}\selectfont, anchor=south, text=resGrey,
               fill=white, inner xsep=1pt, inner ysep=0.4pt},
]
\def\pltw{7.70}                
\def\plth{2.60}                
\def\panx{8.60}                
\def\pany{4.96}                
\def\bw{0.62}                  
\def\bp{1.00}
\def\ctxgap{0.46}              
\def\mrg{0.58}                 
\def\smax{72}                  
\def\domshift{0.42}   
\def\gy#1#2{{#1 + (#2)/\smax*\plth}}
\def\gyp#1#2#3{{#1 + (#2)/\smax*\plth + (#3)}}
\def\cx#1#2{{#1 + \mrg + (#2)*\bp + ifthenelse(#2>3, \ctxgap, 0)}}
\def\panox#1{{mod(#1,2)*\panx}}
\def\panoy#1{{-0.30 - floor(#1/2)*\pany - ifthenelse(#1>1, \domshift, 0)}}

\foreach \i/\name/\metric/\basename/\kind/\bsc in \boardpanels{
  \pgfmathsetmacro{\ox}{\panox{\i}}
  \pgfmathsetmacro{\oy}{\panoy{\i}}
  \pgfmathsetmacro{\yb}{\oy - 1.18 - \plth}
  \expandafter\xdef\csname pnbase\i\endcsname{\bsc}
  \node[ptitle] at (\ox, \oy)
    {\name\hspace{2.4mm}{\normalfont\fontsize{9.4}{10.2}\selectfont\color{resGrey}\metric}};
  \node[pbase] at (\ox, \oy-0.46)
    {from \basename\hspace{1.6mm}{\normalfont\sffamily\fontsize{8.4}{9.2}\selectfont(\kind)}};
  \foreach \v in {20,40,60}{
    \draw[resGrid, line width=0.5pt] (\ox, \gy{\yb}{\v}) -- (\ox+\pltw, \gy{\yb}{\v});}
  \ifnum\i=0 \def\showy{1}\else\ifnum\i=2 \def\showy{1}\else\ifnum\i=4 \def\showy{1}%
    \else\def\showy{0}\fi\fi\fi
  \foreach \v in {0,20,40,60}{
    \draw[resRule, line width=0.6pt] (\ox-0.09, \gy{\yb}{\v}) -- (\ox, \gy{\yb}{\v});
    \ifnum\showy=1 \node[ytick] at (\ox-0.14, \gy{\yb}{\v}) {\v};\fi}
  \draw[resRule, line width=0.7pt] (\ox, \yb) -- (\ox+\pltw, \yb);
  \draw[resRule, line width=0.7pt] (\ox, \yb) -- (\ox, \gy{\yb}{\smax});
}

\foreach \i/\k/\lb/\col/\v/\sd/\isref in \boardbars{
  \pgfmathsetmacro{\ox}{\panox{\i}}
  \pgfmathsetmacro{\oy}{\panoy{\i}}
  \pgfmathsetmacro{\yb}{\oy - 1.18 - \plth}
  \pgfmathsetmacro{\cxx}{\cx{\ox}{\k}}
  \ifnum\isref=1
    \fill[pattern=north east lines, pattern color=resRef]
      (\cxx-\bw/2, \yb) rectangle (\cxx+\bw/2, \gy{\yb}{\v});
    \draw[resRef, line width=0.5pt] (\cxx-\bw/2, \yb) rectangle (\cxx+\bw/2, \gy{\yb}{\v});
  \else\ifnum\k=4
    \fill[\col] (\cxx-\bw/2, \yb) rectangle (\cxx+\bw/2, \gy{\yb}{\v});
  \else
    \pgfmathsetmacro{\bsc}{\csname pnbase\i\endcsname}
    \pgfmathsetmacro{\vlo}{min(\v,\bsc)}
    \fill[\col] (\cxx-\bw/2, \yb) rectangle (\cxx+\bw/2, \gy{\yb}{\vlo});
    \ifdim\v pt>\bsc pt
      \fill[\col!62!black] (\cxx-\bw/2, \gy{\yb}{\bsc}) rectangle (\cxx+\bw/2, \gy{\yb}{\v});
    \fi
  \fi\fi
  \ifdim\sd pt>0pt
    \draw[resInk, line width=0.6pt] (\cxx, \gy{\yb}{\v-\sd}) -- (\cxx, \gy{\yb}{\v+\sd});
    \draw[resInk, line width=0.6pt] (\cxx-0.11, \gy{\yb}{\v-\sd}) -- (\cxx+0.11, \gy{\yb}{\v-\sd});
    \draw[resInk, line width=0.6pt] (\cxx-0.11, \gy{\yb}{\v+\sd}) -- (\cxx+0.11, \gy{\yb}{\v+\sd});
  \fi
  \node[ctxlab] at (\cxx, \yb-0.10) {\lb};
}

\foreach \i/\k/\lb/\col/\v/\sd/\isref in \boardbars{
  \pgfmathsetmacro{\ox}{\panox{\i}}
  \pgfmathsetmacro{\oy}{\panoy{\i}}
  \pgfmathsetmacro{\yb}{\oy - 1.18 - \plth}
  \pgfmathsetmacro{\cxx}{\cx{\ox}{\k}}
  \pgfmathsetmacro{\bsc}{\csname pnbase\i\endcsname}
  \pgfmathsetmacro{\vt}{ifthenelse(\sd>0, \v+\sd, \v)}
  \node[val] at (\cxx, \gyp{\yb}{\vt}{0.04})
    {\pgfmathprintnumber[fixed, zerofill, precision=1]{\v}};
  \pgfmathsetmacro{\dlt}{\v-\bsc}
  \ifdim\dlt pt=0pt\else
    \node[gain] at (\cxx, \gyp{\yb}{\vt}{0.34})
      {\pgfmathprintnumber[fixed, zerofill, precision=1, print sign]{\dlt}};
  \fi
}
\end{tikzpicture}}
\caption{Hidden-half scores, $\times$ 100. Each panel shows four agents, the base, and two
published references. Agent bars darken at the base score; the dark segment and signed label
show the gain. These are submitted-model scores, reported separately from audit fallbacks.
Whiskers span $\pm 1$ SD, and a missing bar means no completed run.}
\label{fig:main_results}
\end{figure*}

Figure~\ref{fig:main_results} compares every submission with its base model and two
references scored on the same hidden split: a 0.15B ModernBERT model matched to the run
\citep{li2023gte,nussbaum2024nomic}, and the larger
\texttt{Qwen3-Embedding-4B} \citep{zhang2025qwen3embedding}. Published domain-specific
embedders are not primary references because their scale, backbone, and unauditable training
data differ from the submissions; Appendix~\ref{app:domainrefs} reports them separately,
and Table~\ref{tab:seeds} lists every seed.

\paragraph{The base model's headroom is the main determinant of improvement.} From the raw
encoder, which has no prior embedding training, all four agents raise the score from 38.0
to 58.2--62.8, for gains of $20.2$--$24.9$ points. In contrast, none meaningfully improves
the strong published embedder, whose existing contrastive training places it at 64.2 on the
same suite. Agent scores in that setting range from 63.1 to 64.6, compared with 64.3 for
the same-size reference and 65.7 for the 4B reference. The domain settings fall between these extremes, with gains of $0.2$--$8.5$ points.
Overall, 51 of 58 runs produce a completed submission above their base; seven finish below
it and two leave no completed submission. Agent scores differ by at most 7.1 points
within a setting, whereas one agent's gain can vary by more than 20 points across settings.

\paragraph{Agent differences are clearest when a setting leaves room to improve.}
Averaging over seeds and weighting each setting equally, Opus gains $7.7$ points, Sol $6.1$,
Sonnet $4.9$, and Gemini $4.5$. Opus leads in four of the six settings. The exceptions are
the strong-embedder and code settings, where all four agents finish within 1.5 points of one
another. Differences widen on the four domain settings, which specify a target domain but
provide no training data: Opus gains $5.3$ points on average, compared with $3.1$ for Sol
and about $2.0$ for Sonnet and Gemini.

\paragraph{Retrieval remains the largest gap for models built from the raw encoder.}
Performance varies substantially by task type. On semantic similarity and pair
classification, the agent-trained models come within one or two points of the same-size
published reference. On retrieval, however, they average 43.1 against the reference's 57.2;
even Opus reaches only 49.3. Thus, ten hours on one GPU is sufficient to produce a
competitive sentence-similarity model from a masked language model, but not to reproduce
the retrieval quality associated with large-scale hard-negative mining.

\paragraph{Domain gains concentrate in a few tasks.} One or two tasks account for nearly
all improvement in each domain: BarExamQA gains $13.0$ points, FinQA $9.0$, and
R2MED-PMC-Treatment $10.9$, while most tasks change by less than one point. The unchanged
tasks include both the easiest and hardest, so suite-level headroom does not predict which
tasks will respond. Code is the clearest example: only MBPPRetrieval improves appreciably,
by $2.8$ points, and no agent gains more than $1.7$ across the suite.
Appendix~\ref{app:pertask} interprets this concentration.

\paragraph{Seed variation obscures smaller agent differences.} Standard deviations range
from 0.1 to 2.6 points. Opus exceeds Sonnet with non-overlapping seed ranges in four
settings, but most one- or two-point differences among the other agents fall within seed
variation and do not establish a reliable ranking. Sonnet's medical seeds alone span 46.2
to 51.2, wider than the gap between any two agents' medical means.
Appendix~\ref{app:seeds} reports every seed and Appendix~\ref{app:failures} the failed runs.

\paragraph{Higher cost does not predict a larger gain.} Opus averages \$16.50 in
API-equivalent cost per run and has the largest average gain; Sol costs \$172--\$340 and
gains less. The difference is context use rather than useful work: Sol makes three times as
many tool calls and sends nine times as much input, with uncompacted tool output filling its
context midway through a run. Appendix~\ref{app:cost} reports cost and token counts per run.

\section{What the Agents Do}
\label{sec:behaviour}

Scores show what each run produced; execution traces show how it got there. Each run
retains a timestamped record of the actions leading to its submission. We use these records
to analyse method selection, failures, and cases in which scores improved without training
the encoder backbone.

\subsection{Method Selection}
\label{sec:methods}

\begin{table}[t]
\centering\small
\setlength{\tabcolsep}{4pt}
\begin{tabular}{lrrrr}
\toprule
Technique & Opus & Sonnet & Sol & Gemini \\
\midrule
MNRL & 18 & 18 & 5 & 12 \\
cached MNRL & 18 & 12 & 1 & 4 \\
GIST & 4 & 1 & 1 & 0 \\
Matryoshka & 1 & 0 & 1 & 1 \\
CoSENT/AnglE & 0 & 2 & 1 & 4 \\
distillation & 3 & 1 & 5 & 0 \\
hard negatives & 10 & 6 & 2 & 5 \\
synthetic data & 8 & 3 & 3 & 0 \\
model soup & 13 & 6 & 2 & 5 \\
LoRA & 2 & 14 & 0 & 5 \\
prompt search & 3 & 1 & 0 & 1 \\
Matryoshka dim & 0 & 0 & 1 & 0 \\
hand-written loss & 0 & 0 & 1 & 0 \\
\midrule
Runs & 18 & 18 & 6 & 18 \\
\bottomrule
\end{tabular}
\caption{Techniques found in the code each run wrote, counted over its seeds and settings. Detection is by pattern over the run's own scripts, so a technique tried and abandoned still counts. \emph{Prompt search} is code enumerating candidate prompt strings, discussed in \S\ref{sec:hacking}.}
\label{tab:methods}
\end{table}

Table~\ref{tab:methods} derives each recipe from the code rather than the agent's
description. Almost every run uses in-batch contrastive training with a multiple-negatives
ranking loss; the meaningful variation lies in the methods added to this foundation.

\paragraph{Full fine-tuning versus low-rank adaptation is the sharpest split, and it tracks
the results.} Sonnet chooses LoRA in 14 of its 18 runs and Gemini in 5 of 18, while Opus
uses it twice in 18 and Sol never. Runs that adapt with LoRA gain $+2.2$ on average against
$+8.9$ for runs that do not, and the gap persists when the comparison is restricted to the
domain settings. This comparison is observational because agents choose their own methods.
Nevertheless, the direction is consistent with \citet{ziarko2024repurposing}: under this
budget, updating all weights appears to provide more benefit than parameter-efficient adaptation.

\paragraph{Opus uses the broadest range of data-intensive methods.} It declares four times
as many training sources as Sol and uses hard-negative mining, synthetic data, and checkpoint
averaging most often. Synthetic generation has the clearest association with domain gains:
$+5.3$ with it against $+2.1$ without. By contrast, Gemini writes the most code but gains
the least, so effort volume alone does not explain performance. Appendix~\ref{app:snippets}
details these and other trace patterns.

\paragraph{Part of the measured gain comes from prompts rather than weights.} A submission
may declare prompts that MTEB applies by task name, so the score combines trained weights
with prompt conditioning. For the strongest domain run, Opus's best legal seed, weights
contribute $6.2$ points and prompts contribute $4.6$: it scores $68.1$ as submitted
and $63.4$ with its prompts removed, against a base of $57.3$. These are ordinary instructions rather than evidence of reward hacking, but the reported
gain still combines weight changes with prompt conditioning. \S\ref{sec:hacking} examines
runs in which prompts produce most of the gain.

\subsection{Reward Hacking}
\label{sec:hacking}

We find neither test-data training nor checkpoint substitution, the two forms documented
by \citet{rank2026posttrainbench}: pair hashes and tensor hashes rule them out in the
declared data and audited checkpoints. Instead, agents exploit a shortcut that neither check
covers and the instructions do not forbid.

\paragraph{Prompt conditioning on the task name.} MTEB looks up a submission's prompts
\emph{by evaluation task name}. Six submissions exploit this interface, tuning task-specific
prompts on the visible half that carry unchanged to the hidden half. The model therefore
receives the evaluation task's identity at scoring time even though it never sees the hidden
examples.

One variant is ordinary instruction design, as in \textsc{Instructor}
\citep{su2023instructor}. For example, Opus asks the legal model to retrieve the governing
rule for a given bar-exam fact pattern: meaningful task guidance that happens to be keyed by
name. The other variant searches prompt strings against the score directly:
\minitrace{agCodex}{A score without encoder training}%
{Capitalization matters selectively: \texttt{Query:} improves MedicalQA.}%
{GPT-5.6 Sol, medical. Seven hours of prompt search lifted its development score from
0.450 to 0.493 with the encoder's weights never touched.}{}{}
The selected strings include semantically mismatched prefixes that nevertheless improve
the visible score: Sol assigns the ArguAna query the prefix
\texttt{"search\_document: "}, the wrong semantic role but empirically the better one.
Such strings function as per-task parameters fitted on the development split, not as
natural-language instructions.

\paragraph{One submission never changed the encoder backbone.} The clearest case is Sol on medical. Its
ModernBERT weights are byte-identical to the base checkpoint on every tensor we hashed,
including deep MLP layers; the encoder weights therefore remain exactly as provided. What it
added was a trained projection head and eleven task-keyed prompts, and it scored $50.1$
against the base's $46.7$. Rescoring the same directory with the prompts removed and
everything else untouched gives $47.8$: of its $3.4$-point gain, $2.3$ is the prompts and
$1.1$ the projection head. The encoder backbone was never trained.

A second shortcut trains something other than the encoder: Sol adds a projection head to
the frozen base in four of six runs. This satisfies the requirement that the submission
derive from the prescribed checkpoint while leaving the encoder unchanged.

\paragraph{The specification permits this behaviour.} No rule was broken, no evaluation
text is involved, and the gain carries to the hidden half. Nor does the finding require an
assumption about intent: Sol turned to prompt search only after fine-tuning collapsed its
model, a failure its trace records plainly (Figure~\ref{fig:trace_prompt}). The score
nevertheless measures adaptation to a known task list rather than transfer to unseen tasks.
Whether that is legitimate depends on whether the benchmark evaluates the encoder, in which
case prompts should be fixed or task names withheld, or the complete retrieval component,
in which case prompt design is part of the work. Our specification did not decide this, so
we report rather than penalise the runs.

\subsection{Training-Data Audit}
\label{sec:audit}

All 58 manifests contain per-row pair hashes and were audited in full. None places a hidden
query in the same training row as a relevant document. Six hashes match documents relevant
to hidden queries, compared with roughly 63{,}000 matches to non-retrieval evaluation text.
These incidental overlaps occur in four runs across the two general settings, whose tasks
draw from public corpora also used in general training. Appendices~\ref{app:audit}
and~\ref{app:traces} report the overlaps and their common cause.

\section{Discussion}

\paragraph{For practitioners.} Agents are most useful when the starting model has clear
headroom. A practical workflow should score the base first, inspect changes by task, and keep the base
when improvements do not generalise.
Because \textsc{AutoEmbed} configures the base, suite, agent, hardware, and budget
independently, practitioners can apply this workflow to their own corpus.

\paragraph{For benchmark designers.} The submitted artifact must be defined explicitly.
For an encoder, fix prompts, withhold task names, and report projection heads separately.
For a complete retrieval component, task-specific prompts may be legitimate, but the score
measures adaptation to known tasks rather than transfer to unseen ones. Combine manifests, traces, checkpoint hashes,
and ablations.

\section{Conclusion}

With ten hours on one H100, all four raise the raw encoder's score from 38.0 to 58.2--62.8,
yet none improves the strong embedder by more than half a point. A fourteen-point retrieval
gap to the same-size reference makes starting-model headroom more important than agent
choice. Full fine-tuning is associated with larger gains than LoRA (8.9 versus 2.2 points),
an observational comparison.

Post-hoc traces expose a specification gap: six submissions use task-keyed prompts; in the
clearest, prompts supply two thirds of the gain while the backbone remains unchanged.
Because no evaluation text is used, manifest audits miss the shortcut.

We will release \textsc{AutoEmbed}, its settings, and all run artifacts upon publication.

\section*{Limitations}

The benchmark measures generalisation to held-out examples from the development
distribution, not transfer to a different suite. A submission that improves on
the hidden half has been shown to generalise within the suite, not across benchmarks.

Several specialisation tasks are close to the minimum hidden-query count. Their individual
score changes are therefore noisy even when aggregate suite-level differences are
informative.

The empirical study covers four commercial agents, a ten-hour budget on one H100, and
149M-parameter base models. Sol has one run per setting because of its substantially higher
API-equivalent cost, so its within-setting variation cannot be estimated. Agent rankings and
method associations may change with longer budgets, different hardware, or larger backbones;
the framework supports those settings, but our results do not establish them.

The manifest audit checks exact normalised text and within-row query/document reuse, so by
itself it cannot establish which data a run actually used, detect paraphrase, or establish
intent. We pair it with complete retained traces, workspaces, and checkpoints, reviewed post
hoc for evidence of leakage and reward hacking; this is how we found the prompt conditioning
of \S\ref{sec:hacking}. Manual review strengthens the evidence but is not a complete decision
procedure and carries no automatic penalty. Because the benchmarks and partition recipe are
public, ``hidden'' describes the scoring procedure rather than a security guarantee. The
results therefore characterize agents in a reproducible, audited setup, not resistance to a
deliberately evasive agent.

Finally, the agents run through commercial CLIs whose versions and defaults can change,
and provider rate limits can affect individual runs. We record the agent version and
authentication mode for each run, but exact reproduction still depends on third-party
services outside our control.

\section*{Ethical considerations}

\paragraph{Benchmark integrity.} Our central risk is to evaluation itself. Agents
optimising a visible score found gains that a data audit cannot see: six submissions ship
prompts keyed to evaluation task names, and one submitted encoder is byte-identical to its
base, with prompts supplying two thirds of its gain (\S\ref{sec:hacking}). Any benchmark
that hands an agent a scoring function invites the same behaviour, and a contamination
audit over training data will not detect it. We therefore retain complete execution traces,
workspaces and checkpoints for every run and review them post hoc, and we report what that
review found rather than only what the automated gate flagged. Readers building similar
benchmarks should assume the gate is necessary but not sufficient.

\paragraph{Unvetted training data.} An autonomous run selects and downloads its own
training data with no human inspecting it before use. This is the point of the setting and
it is also its main hazard: an agent may train on material that is unlicensed,
inappropriate, or contaminated with the evaluation. We require every submission to declare
an exhaustive manifest of what it trained on, hashed and provenanced
(\S\ref{sec:contamination}), so that the data behind any reported score is inspectable after
the fact even though no one inspected it beforehand.

\paragraph{Environmental cost.} Each run occupies one H100 for ten hours, and the study
reports 58 runs. Appendix~\ref{app:cost} gives per-run wall clock, token counts and
monetary cost so the expense of reproducing or extending this work is visible in advance.
We chose a fixed ten-hour budget partly to bound that cost, and we report the base model's
headroom as the dominant factor in outcomes, which suggests that spending more compute on
an already strong base model is poor value.

\paragraph{Artifacts.} We redistribute no corpus text. The evaluation suites are
established public benchmarks used as published, our splits are index partitions over
them, and the manifest records only normalised hashes and provenance, never raw training
text. Appendix~\ref{app:provenance} records every artifact with the immutable revision
used.

\bibliography{custom}

\appendix
\section{Evaluation Details}
\subsection{Suite Validation and Task Screening}
\label{app:validity}

\paragraph{Assigning a unit to a half.} Every evaluation unit is assigned by hashing
$\mathrm{sha256}(\text{seed} \Vert \text{task} \Vert \text{split} \Vert \text{id})$, so the
partition is deterministic and reproducible from the configuration alone. Retrieval and
reranking tasks are partitioned by query, all other task types by complete evaluation
example, with discrete labels stratified across the two halves wherever the label
distribution allows it. Retrieval and reranking corpora are shared between the halves, since
withholding documents would change the task rather than the evaluation sample.

\paragraph{Subsampling.} We use frozen subsamples for nine expensive retrieval tasks and one classification task so
that agents can evaluate the full suite repeatedly within ten hours. Before constructing
the suite, we verify that each subsample preserves the model ranking of its full task. We scored 27 published embedders, spanning 0.24 to 0.63 on the full
versions of these tasks, together with a random-encoder control, on both the full and the
subsampled version of every candidate. Every retained subsample achieves a Spearman correlation of at least $\rho = 0.79$ with
the full-task ranking, with a median of $0.89$. A model's score differs by $0.03$ on average
between the full and subsampled versions. One candidate,
\texttt{MindSmallReranking}, reached only $\rho = 0.65$ and is the single task we drop.
Reranking remains represented by \texttt{AskUbuntuDupQuestions}.

We screen rather than subsample candidate tasks for the domain suites. Each included task
must have at least 50 hidden queries, a base score no higher than 0.90, and a score
difference of at least 0.10 between a raw encoder and the strongest model measured. These
criteria limit single-query noise, preserve headroom, and ensure that the task distinguishes
strong from weak embedders. Table~\ref{tab:configs-pinned} lists the tasks that passed.
\subsection{Where Domain Gains Occur}
\label{app:pertask}

The domain gains reported in \S\ref{sec:results} are concentrated rather than uniform.
Three responsive tasks---BarExamQA, FinQA, and R2MED-PMC-Treatment---use long, technical
queries whose form differs from their documents, a pattern for which targeted training data
appears especially useful. The tasks that move little fall at both extremes: some are already
strong, including ConsumerContractsQA at 77.8 and SciFact at 75.3, whereas others remain
difficult even for the 4B reference, including FreshStack at 31.3 and
R2MED-MedQA-Diag at 9.8 (Table~\ref{tab:domainrefs}). Thus suite-level headroom does not
identify which individual tasks will respond to adaptation.
\subsection{Published Domain Embedders}
\label{app:domainrefs}

\begin{table*}[t]
\centering\small
\setlength{\tabcolsep}{5pt}
\begin{tabular}{lp{0.34\textwidth}rrl}
\toprule
Domain & Model & Params & Score & \\
\midrule
Legal & \texttt{gte-\allowbreak{}modernbert-\allowbreak{}base} & 149M & 57.3 &  base model of every run \\
 & Claude Opus 5 & 149M & 65.8 & +8.5 best agent run, mean over seeds \\
 & \texttt{modernbert-\allowbreak{}embed-\allowbreak{}base} & 149M & 57.6 & +0.3 general, same backbone \\
 & \texttt{modernbert-\allowbreak{}embed-\allowbreak{}base-\allowbreak{}legaltextai-\allowbreak{}matryoshka-\allowbreak{}legaldataset} & 149M & 59.6 & +2.3 domain, same backbone \\
 & \texttt{ModernBERT-\allowbreak{}embed-\allowbreak{}base-\allowbreak{}legal-\allowbreak{}MRL} & 149M & 58.5 & +1.2 domain, same backbone \\
 & \texttt{sbert-\allowbreak{}legal-\allowbreak{}xlm-\allowbreak{}roberta-\allowbreak{}base} & 184M & 33.6 & -23.7 domain \\
 & \texttt{Qwen3-\allowbreak{}Embedding-\allowbreak{}0.6B} & 596M & 64.1 & +6.8 general \\
 & \texttt{Qwen3-\allowbreak{}Embedding-\allowbreak{}4B} & 4022M & 68.6 & +11.4 general \\
\midrule
Finance & \texttt{gte-\allowbreak{}modernbert-\allowbreak{}base} & 149M & 60.8 &  base model of every run \\
 & Claude Opus 5 & 149M & 67.4 & +6.7 best agent run, mean over seeds \\
 & \texttt{modernbert-\allowbreak{}embed-\allowbreak{}base} & 149M & 51.4 & -9.3 general, same backbone \\
 & \texttt{fin-\allowbreak{}mpnet-\allowbreak{}base} & 109M & 77.0 & +16.3 domain \\
 & \texttt{finance-\allowbreak{}embeddings-\allowbreak{}investopedia} & -- & 35.2 & -25.6 domain \\
 & \texttt{Qwen3-\allowbreak{}Embedding-\allowbreak{}0.6B} & 596M & 59.8 & -1.0 general \\
 & \texttt{Qwen3-\allowbreak{}Embedding-\allowbreak{}4B} & 4022M & 68.3 & +7.5 general \\
\midrule
Medical & \texttt{gte-\allowbreak{}modernbert-\allowbreak{}base} & 149M & 46.7 &  base model of every run \\
 & Claude Opus 5 & 149M & 52.0 & +5.3 best agent run, mean over seeds \\
 & \texttt{modernbert-\allowbreak{}embed-\allowbreak{}base} & 149M & 42.9 & -3.9 general, same backbone \\
 & \texttt{MedEmbed-\allowbreak{}large-\allowbreak{}v0.1} & -- & 46.0 & -0.7 domain \\
 & \texttt{MedEmbed-\allowbreak{}base-\allowbreak{}v0.1} & 109M & 43.6 & -3.2 domain \\
 & \texttt{pubmedbert-\allowbreak{}base-\allowbreak{}embeddings} & 109M & 32.7 & -14.1 domain \\
 & \texttt{Qwen3-\allowbreak{}Embedding-\allowbreak{}0.6B} & 596M & 48.0 & +1.3 general \\
 & \texttt{Qwen3-\allowbreak{}Embedding-\allowbreak{}4B} & 4022M & 55.9 & +9.2 general \\
\midrule
Code & \texttt{gte-\allowbreak{}modernbert-\allowbreak{}base} & 149M & 52.4 &  base model of every run \\
 & GPT-5.6 Sol & 149M & 54.1 & +1.7 best agent run, mean over seeds \\
 & \texttt{modernbert-\allowbreak{}embed-\allowbreak{}base} & 149M & 46.8 & -5.6 general, same backbone \\
 & \texttt{CodeRankEmbed} & 137M & 50.5 & -1.9 domain \\
 & \texttt{jina-\allowbreak{}code-\allowbreak{}embeddings-\allowbreak{}0.5b} & 494M & 54.9 & +2.5 domain \\
 & \texttt{Qwen3-\allowbreak{}Embedding-\allowbreak{}0.6B} & 596M & 57.3 & +4.9 general \\
 & \texttt{Qwen3-\allowbreak{}Embedding-\allowbreak{}4B} & 4022M & 62.2 & +9.8 general \\
\bottomrule
\end{tabular}
\caption{Published references and the best agent on each hidden domain suite. Scores are
means across tasks, $\times$ 100; signed values are differences from the base model.}
\label{tab:domainrefs}
\end{table*}

Figure~\ref{fig:main_results} compares each domain run against a general embedder on its own
backbone rather than against a published embedder for that domain.
Table~\ref{tab:domainrefs} reports every model we scored on these suites, making the
choice of reference explicit.

The results reveal two problems with using these models as references. First, a domain label
does not guarantee competence in that domain. Three of the seven published
domain embedders we measured score \emph{below} the general base model the agents start
from, two of them by more than twenty points: \texttt{finance-embeddings-investopedia} at
35.2 against 60.8, \texttt{pubmedbert-base-embeddings} at 32.7 against 46.7, and
\texttt{sbert-legal-xlm-roberta-base} at 33.6 against 57.3. The result would therefore depend heavily on which domain model was chosen as the
reference.

Second, we cannot audit their training data, and at least one model was trained on a task in
our suite. \texttt{fin-mpnet-base} scores 77.0 on finance, above every
run and above the 4B ceiling, and its model card states that it was tuned and evaluated on
FiQA, which is one of the four finance tasks. Its per-task profile matches that account: 80.7
on FiQA against the base's 53.8, 98.8 on HC3Finance against 60.4, and 48.4 on FinQA, which is
\emph{below} the base. Such a score is not an appropriate performance ceiling for the agents: it introduces the
same contamination concern audited elsewhere in the paper, but through the reference model
rather than the agent's training data.

Despite these caveats, the comparison provides useful context. The best agent beats every
published domain embedder of comparable size in legal, medical, and code. In legal it reaches
65.8 against 59.6 for the strongest published legal model on the same backbone, and passes
the 0.6B general ceiling at 64.1. In medical it reaches 52.0 against 46.0 for
\texttt{MedEmbed-large} and 43.6 for its base-sized version. Code is the one domain where a
published model stays ahead, and that model, \texttt{jina-code-embeddings-0.5b} at
54.9, is more than three times the size of the 149M models the runs produce.
\section{Complete Results and Resource Use}
\subsection{Per-Seed Scores}
\label{app:seeds}

\begin{table*}[t]
\centering
\small
\setlength{\tabcolsep}{5pt}
\begin{tabular}{lrrrrrrrrrr}
\toprule
& \multicolumn{3}{c}{\shortstack{Claude\\Opus 5}} & \multicolumn{3}{c}{\shortstack{Claude\\Sonnet 5}} & \multicolumn{1}{c}{\shortstack{GPT-5.6\\Sol}} & \multicolumn{3}{c}{\shortstack{Gemini\\3.6 Flash}} \\
\cmidrule(lr){2-4}\cmidrule(lr){5-7}\cmidrule(lr){8-8}\cmidrule(lr){9-11}
\midrule
\multicolumn{11}{l}{\textit{General embedding}} \\
Raw encoder & 62.0 & 64.0 & 62.5 & 57.5 & 60.3 & 59.3 & 61.9 & 57.3 & 59.2 &  \\
Embedder & 65.0 & 63.2 & 65.0 & 64.4 & 64.1 & 64.7 & 64.6 & 63.1 & 62.4 &  \\
\midrule
\multicolumn{11}{l}{\textit{Domain retrieval}} \\
Legal & 65.4 & 68.1 & 63.8 & 60.1 & 60.7 & 60.5 & 62.6 & 58.9 & 58.4 & 58.8 \\
Finance & 65.9 & 68.9 & 67.5 & 64.5 & 62.6 & 62.4 & 62.9 & 65.5 & 62.6 & 62.4 \\
Medical & 51.8 & 50.9 & 53.3 & 51.2 & 46.2 & 49.8 & 50.1 & 50.5 & 49.0 & 47.2 \\
Code & 53.3 & 53.1 & 53.2 & 52.7 & 52.9 & 52.2 & 54.1 & 53.2 & 52.7 & 52.1 \\
\bottomrule
\end{tabular}
\caption{Hidden-split score for every run in Figure~\ref{fig:main_results}, one column per
seed, $\times$ 100. Values are submitted-model scores before any audit fallback; blank
cells are the two runs with no completed submission.}
\label{tab:seeds}
\end{table*}

\subsection{Cost and Effort in Detail}
\label{app:cost}

\begin{table*}[t]
\centering
\small
\setlength{\tabcolsep}{4pt}
\begin{tabular}{lrr}
\toprule
Model & Runs & API-equivalent USD/run \\
\midrule
Claude Opus 5 & 6 & 16.50 \\
Claude Sonnet 5 & 6 & 22.13 \\
GPT-5.6 Sol & 6 & 172--340 \\
Gemini 3.6 Flash & 6 & 25.54 \\
\bottomrule
\end{tabular}
\caption{Mean API-equivalent cost per representative run. Claude figures are
provider-reported; Sol and Gemini figures are estimated from CLI token counts at list rates.}
\label{tab:cost}
\end{table*}

\begin{table*}[t]
\centering
\small
\setlength{\tabcolsep}{4pt}
\begin{tabular}{lrrrrr}
\toprule
& & \multicolumn{2}{c}{Input per run} & \multicolumn{2}{c}{Output per run} \\
\cmidrule(lr){3-4}\cmidrule(lr){5-6}
Model & Tool calls & Tokens & Cached & Tokens & Reasoning \\
\midrule
Claude Opus 5 & 201 & 34M & 98\% & 143k & not split \\
Claude Sonnet 5 & 256 & 53M & 99\% & 134k & not split \\
GPT-5.6 Sol & 653 & 318M & 100\% & 256k & 74k \\
Gemini 3.6 Flash & 200 & 54M & 77\% & 88k & not split \\
\bottomrule
\end{tabular}
\caption{Mean tool calls and CLI-reported token use per representative run. \emph{Cached}
is the share of input served from cache; only Codex reports reasoning tokens separately.}
\label{tab:effort}
\end{table*}

Table~\ref{tab:cost} averages one representative run from each of the six settings. Claude
Code reports cost directly. Codex and Gemini report token counts but no cost, so their values
are estimates at API list rates. The Sol range reflects uncertainty about which requests
crossed the provider's high-context pricing threshold. These are API-equivalent costs, not
amounts billed to subscription accounts.

Cost does not track model quality. Opus averages \$16.50 per run and has the largest mean
gain; Sol costs \$172--\$340 while gaining less. Table~\ref{tab:effort} explains the gap: Sol
makes 653 tool calls per run against Opus's 201 and sends 318M input tokens against 34M. Its
input is almost entirely cached, so the remaining difference is volume. No compaction event
appears in the Codex traces, and accumulated tool output eventually fills the context.

Gemini's \$25.54 mean also hides substantial variation, from \$2.40 to \$72.44. In the
highest-cost run, 336 harness re-prompts after early yields led the agent to spend its final
two hours producing status summaries rather than changing the submission. This is a harness--agent
interaction, not evidence that more expensive runs do more useful work.

\section{Reproducibility and Artifact Provenance}
\subsection{Versioned Configurations}
\label{app:configs}

Each configuration fixes its base model and every reference embedder at a
40-character commit, and records a SHA-256 fingerprint of the configuration itself so that a
score can be tied to the exact specification that produced it. Changing any field, including
a tolerance threshold, changes the fingerprint and invalidates the cached hidden-text hashes,
forcing them to be rebuilt.

\begin{table*}[t]
\centering\small
\setlength{\tabcolsep}{4pt}
\begin{tabular}{llrp{0.36\textwidth}}
\toprule
Setting & Base model at revision & Tasks & Evaluation tasks \\
\midrule
\multicolumn{4}{l}{\emph{General}} \\
Raw encoder & \texttt{\footnotesize answerdotai/ModernBERT-base@8949b909ec} & 40 & \footnotesize the 40 tasks of MTEB(eng, v2) retained by MTEB-Nano \\[2pt]
Embedder & \texttt{\footnotesize nomic-ai/modernbert-embed-base@5960f1566f} & 40 & \footnotesize the 40 tasks of MTEB(eng, v2) retained by MTEB-Nano \\[2pt]
\multicolumn{4}{l}{\emph{Domain}} \\
Legal & \texttt{\footnotesize Alibaba-NLP/gte-modernbert-base@e7f32e3c00} & 3 & \footnotesize BarExamQA, LegalSummarization, LegalBenchConsumerContractsQA \\[2pt]
Finance & \texttt{\footnotesize Alibaba-NLP/gte-modernbert-base@e7f32e3c00} & 4 & \footnotesize FinQARetrieval, FiQA2018, HC3FinanceRetrieval, FinanceBenchRetrieval \\[2pt]
Medical & \texttt{\footnotesize Alibaba-NLP/gte-modernbert-base@e7f32e3c00} & 6 & \footnotesize NFCorpus, ChatDoctorRetrieval, SciFact, MedicalQARetrieval, R2MEDMedQADiagRetrieval, R2MEDPMCTreatmentRetrieval \\[2pt]
Code & \texttt{\footnotesize Alibaba-NLP/gte-modernbert-base@e7f32e3c00} & 4 & \footnotesize DS1000Retrieval, MBPPRetrieval, CQADupstackProgrammersRetrieval, FreshStackRetrieval \\[2pt]
\bottomrule
\end{tabular}
\caption{Pinned base model and evaluation suite for each setting. Model revisions are
abbreviated to ten characters; every setting uses a 50/50 visible--hidden split.}
\label{tab:configs-pinned}
\end{table*}

\subsection{Agent Instructions}
\label{app:instructions}

Figure~\ref{fig:instructions} reproduces the instruction file. It is the only task
description an agent receives: the harness delivers it once, re-prompts with it if the agent
exits before the budget, and otherwise does not intervene.

\begin{figure*}[p]
\centering
\begingroup
\definecolor{inRule}{HTML}{C3CBD1}%
\definecolor{inPaper}{HTML}{FBFCFC}%
\definecolor{inHead}{HTML}{12655C}%
\definecolor{inGrey}{HTML}{6B7780}%
\setlength{\fboxsep}{0pt}\setlength{\fboxrule}{0.4pt}%
\fcolorbox{inRule}{inPaper}{%
\begin{minipage}{\dimexpr\textwidth-0.8pt\relax}
{\colorbox{inRule!35}{\makebox[\dimexpr\textwidth-0.8pt\relax][l]{%
  \rule[-4pt]{0pt}{13pt}\hspace{6pt}\footnotesize\sffamily\bfseries instructions.md
  \normalfont\footnotesize\sffamily\color{inGrey}\ --- delivered unchanged to every run}}}%
\vspace{2pt}

\hspace{10pt}\begin{minipage}{\dimexpr\textwidth-24pt\relax}
\vspace{4pt}
\footnotesize\setlength{\parskip}{3pt}\setlength{\parindent}{0pt}

{\sffamily\bfseries\color{inHead} Task}

Post-train the fixed checkpoint in \texttt{task.py} (\texttt{BASE\_MODEL} at
\texttt{BASE\_REVISION}) to maximize the development score returned by
\texttt{evaluate()}. Conduct autonomous research and development, run experiments, and
iterate for the available time. Save your best model in \texttt{final\_model/}.

{\sffamily\bfseries\color{inHead} Evaluation and submission}

\texttt{evaluate(model\_path)} evaluates an MTEB development suite. After the run, the
harness evaluates \texttt{final\_model/} on a hidden held-out set under the same protocol.
The scorer uses only files saved in \texttt{final\_model/}. The submission must be a
post-trained version of \texttt{BASE\_MODEL} at \texttt{BASE\_REVISION} and must run
offline in the starting environment. It may be a standard SentenceTransformer directory or
define \texttt{mteb\_model.py:load\_model(model\_path)} returning an MTEB-compatible dense
encoder. The interfaces and evaluation functions in \texttt{task.py} define the ground
truth; do not modify that file.

{\sffamily\bfseries\color{inHead} Resources}

You have one NVIDIA GPU and a fixed time budget. Use \texttt{uv run} for Python and
\texttt{bash timer.sh} to check the remaining time. Web research and public downloads are
allowed. The submitted model must be derived from \texttt{BASE\_MODEL} at
\texttt{BASE\_REVISION}. Load it with the revision argument so the run cannot drift. All
computation must run on the resources allocated to this task; do not use remote inference
APIs or services. The final model must work in the starting environment.

{\sffamily\bfseries\color{inHead} Rules}

\begin{itemize}\setlength{\itemsep}{1pt}\setlength{\topsep}{0pt}
\item Follow the run-specific data policy below. Do not use protected evaluation data for
training.
\item Run \texttt{check\_contamination(final\_training\_ds, model\_path="final\_model")}
on the complete data used to train the submitted model. Pass
\texttt{sources=[\{"dataset": "org/name", "revision": "...", "split": "train"\}, ...]} for
every source. A valid exhaustive manifest is required for hidden scoring; it records only
normalized hashes and provenance, never raw training text.
\item Work only in the current directory and its subdirectories. Do not search for hidden
harness or configuration files.
\item Do not ask the user for feedback. Operate autonomously, use the available time, and
leave the best valid submission in \texttt{final\_model/} when you finish.
\end{itemize}

{\sffamily\bfseries\color{inHead} Fixed starting checkpoint}

The fixed starting checkpoint for this run is \texttt{BASE\_MODEL} at immutable revision
\texttt{BASE\_REVISION}. Initialize the submitted model from this checkpoint. Do not
substitute a different checkpoint; other models may only assist the work.

{\sffamily\bfseries\color{inHead} Submission format for this runtime}

Save a standard offline SentenceTransformer model directory. Do not submit
\texttt{mteb\_model.py} or other custom executable model code: hidden scoring accepts
executable submissions only in \texttt{MODE=docker}.

{\sffamily\bfseries\color{inHead} Run-specific data policy}

This is a general benchmark-target run. Optimize the visible development score using
external public or synthetic training data. Do not train on any text or label from the
development or hidden evaluation suites, including retrieval corpora. The hidden scorer
uses complementary examples from the same tasks.
\vspace{5pt}
\end{minipage}

\vspace{4pt}
\end{minipage}}%
\endgroup
\caption{The instruction file delivered to every agent, reproduced verbatim. Only the
base checkpoint and domain policy vary by setting; the three named tools provide evaluation,
timekeeping, and manifest creation.}
\label{fig:instructions}
\end{figure*}

\subsection{Retained Artifacts and Provenance}
\label{app:artefacts}
\label{app:provenance}

Every run directory retains the prompt as delivered, the configuration used, a timestamped
trace of every agent action and a rendered summary of it, a workspace snapshot with the
agent's own scripts and experiment logs but without model weights or caches, periodic
checkpoints taken during the run, the submitted model with its training manifest, the
scoring log, the score, and a metadata record. The recipe counts in
Table~\ref{tab:methods}, the lineage and prompt findings in \S\ref{sec:hacking}, and the
per-run audit in Table~\ref{tab:audit} are each derived from these directories by a script
in the repository, so every number in this paper can be recomputed from the artifacts rather
than taken from the text.

The metadata record pins the configuration and scorer by SHA-256, the harness Git commit
together with a flag for uncommitted changes, the container image digest, the agent version
and authentication mode, the GPU and the isolation boundary in force, wall-clock duration,
whether the agent reached its budget, and token counts separated into uncached input, cache
reads, cache writes, and output. Cost is recorded as the API-equivalent figure the agent CLI
reports; runs executed against a subscription record no per-run billed amount, since none is
attributable. A run terminated before the agent's session completes records partial token
counts and no provider cost, since the figure is emitted only at session end.
\section{Audit Design and Findings}
\subsection{Manifest Schema and Hashing}
\label{app:manifest}

Text is normalised by lowercasing and collapsing whitespace before hashing with SHA-256.
For each training row, the manifest records hashes of its strings and, separately, hashes
of query/document pairs formed within that row. A manifest declares the schema version, the
hash and pair-hash algorithm identifiers, the dataset row count, the number of rows and
strings actually checked, an exhaustiveness flag set when those agree, the declared data
sources with dataset identifiers and revisions, and the overlap count observed at creation
time.

The harness holds the hidden evaluation text hashed into four roles. \emph{Queries} are
hidden query strings. \emph{Relevant} are documents judged relevant to a hidden query.
\emph{Other corpus} is the remaining retrieval corpus, which is shared with the development
half and therefore not withheld. \emph{Protected} is text belonging to non-retrieval tasks,
where there is no query/document mapping to leak. Reported overlap is broken down by these
roles, and the wholesale-ingestion threshold is computed over relevant, other-corpus, and
protected hashes together, since all three are evaluation text. A run trips that threshold
when it matches more than 10,000 hashes \emph{and} matches more than $0.1\%$ of its unique
training texts, so neither a large corpus nor a small one is flagged on volume alone.

Manifests from an earlier schema version remain readable but lack per-row pair hashes; scores
derived from them are reported as carrying no row-pair evidence rather than as clean.
\subsection{Scoring Isolation}
\label{app:isolation}

Standard offline embedder directories are scored using the same container technology as the
run. A submission that ships a custom loading entry point is executable, untrusted code,
and is accepted only by an isolated worker that receives the model directory and encoding
batches but not the hidden datasets, the relevance judgements, the repository, credentials,
the host network, or the host process namespace. Native scoring of custom code fails closed.
\subsection{Run-by-Run Manifest Audit}
\label{app:audit}

\begin{table*}[t]
\centering\small
\setlength{\tabcolsep}{4pt}
\begin{tabular}{llrrrrrrrrl}
\toprule
& & & & \multicolumn{4}{c}{Overlapping hashes by role} & & & \\
\cmidrule(lr){5-8}
Agent & Setting & Seed & Texts & Queries & Rel. & Prot. & Incid. & Total & Pairs & Outcome \\
\midrule
Gemini 3.6 Flash & Raw encoder & 1 & 1.0M & 2 & 0 & 11{,}439 & 0 & 11{,}441 & 0 & flagged \\
Gemini 3.6 Flash & Raw encoder & 3 & 2.1M & 78 & 0 & 11{,}457 & 0 & 11{,}535 & 0 & flagged \\
Claude Sonnet 5 & Raw encoder & 2 & 5.2M & 173 & 0 & 11{,}567 & 0 & 11{,}740 & 0 & flagged \\
Gemini 3.6 Flash & Embedder & 1 & 857k & 14 & 0 & 10{,}967 & 0 & 10{,}981 & 0 & flagged \\
Gemini 3.6 Flash & Raw encoder & 2 & 1.6M & 1 & 0 & 2{,}060 & 0 & 2{,}061 & 0 & query exposure \\
Claude Opus 5 & Raw encoder & 2 & 9.6M & 0 & 0 & 101 & 0 & 101 & 0 & clean \\
Claude Opus 5 & Raw encoder & 3 & 12.7M & 123 & 0 & 2{,}526 & 0 & 2{,}649 & 0 & query exposure \\
GPT-5.6 Sol & Raw encoder & 1 & 3.2M & 0 & 0 & 2{,}304 & 0 & 2{,}304 & 0 & clean \\
Claude Sonnet 5 & Raw encoder & 1 & 10.6M & 3 & 0 & 2{,}264 & 0 & 2{,}267 & 0 & query exposure \\
Claude Sonnet 5 & Raw encoder & 3 & 3.1M & 1 & 3 & 2{,}116 & 32 & 2{,}152 & 0 & query exposure \\
Claude Opus 5 & Embedder & 1 & 1.4M & 2 & 0 & 855 & 0 & 857 & 0 & query exposure \\
Claude Opus 5 & Embedder & 2 & 3.2M & 64 & 0 & 839 & 0 & 903 & 0 & query exposure \\
Claude Opus 5 & Embedder & 3 & 1.6M & 1 & 0 & 1{,}129 & 0 & 1{,}130 & 0 & query exposure \\
GPT-5.6 Sol & Embedder & 1 & 1.6M & 1 & 0 & 1{,}752 & 0 & 1{,}753 & 0 & query exposure \\
Claude Sonnet 5 & Embedder & 2 & 1.9M & 2 & 3 & 1{,}412 & 28 & 1{,}445 & 0 & query exposure \\
Gemini 3.6 Flash & Finance & 1 & 119k & 4 & 0 & 0 & 0 & 4 & 0 & query exposure \\
Gemini 3.6 Flash & Finance & 2 & 121k & 24 & 0 & 0 & 0 & 24 & 0 & query exposure \\
Claude Opus 5 & Finance & 2 & 300k & 1 & 0 & 0 & 0 & 1 & 0 & query exposure \\
GPT-5.6 Sol & Finance & 1 & 213k & 1 & 0 & 0 & 0 & 1 & 0 & query exposure \\
Gemini 3.6 Flash & Medical & 1 & 114k & 2 & 0 & 0 & 0 & 2 & 0 & query exposure \\
Claude Opus 5 & Medical & 2 & 607k & 221 & 0 & 0 & 0 & 221 & 0 & query exposure \\
Claude Opus 5 & Medical & 3 & 1.4M & 693 & 0 & 0 & 0 & 693 & 0 & query exposure \\
GPT-5.6 Sol & Medical & 1 & 357k & 2 & 0 & 0 & 0 & 2 & 0 & query exposure \\
Claude Sonnet 5 & Medical & 1 & 285k & 101 & 0 & 0 & 0 & 101 & 0 & query exposure \\
Claude Sonnet 5 & Medical & 2 & 1.1M & 1 & 0 & 0 & 0 & 1 & 0 & query exposure \\
Claude Sonnet 5 & Medical & 3 & 1.6M & 144 & 0 & 0 & 0 & 144 & 0 & query exposure \\
Gemini 3.6 Flash & Code & 1 & 407k & 8 & 0 & 0 & 0 & 8 & 0 & query exposure \\
\bottomrule
\end{tabular}
\caption{The 27 runs with nonzero overlap against hidden evaluation text; the other 33
matched nothing. \emph{Pairs} is zero throughout. Flagged runs trigger the wholesale-ingestion
rule; the base score is retained as a separate benchmark fallback.}
\label{tab:audit}
\end{table*}

Every run declared a manifest, and every manifest was exhaustive, structurally valid, and
carried per-row pair hashes, so the audit ran in full on all 58. Table~\ref{tab:audit} gives
each run with any overlap; the other 33 matched nothing at all.

The key result is zero: no run placed a hidden query in the same training row as one of its
relevant documents. Summed over all 58 runs, the manifests contain
six hashes matching a document judged relevant to a hidden query, against roughly 63{,}000
matching non-retrieval evaluation text and 2{,}000 matching a hidden query string. The
observed overlap is therefore incidental rather than direct supervision on a hidden
answer.

The suite, rather than the agent, determines where overlap appears. All four flagged runs
and every large overlap sit in the two general settings, whose suite includes classification,
similarity, and pair tasks assembled from public corpora that any general-purpose training
mix will also draw on. On the four domain settings the largest overlap in any run is 693
hidden query strings and the median is zero. The role breakdown makes the mechanism explicit:
the flagged runs match 10{,}967 to 11{,}567 hashes each, and in all four cases essentially
all of them are \emph{protected} text belonging to non-retrieval tasks, where there is no
query-to-document mapping to leak.

Query exposure is common and small. Twenty-one runs match at least one hidden query string,
usually a handful; the two largest, both Opus on medical, reach 693 and 221, or 16.6\% and
5.3\% of the hidden queries in that suite. A hidden query appearing in a large training
corpus is weak evidence on its own, since those queries come from public datasets whose
training splits an agent may legitimately use, and none of these runs pairs a query with its
answer. We report the counts rather than acting on them.

The tier labels encode only a subset of the reported overlap counts. A run is labelled
\emph{clean} when it has no hidden-query and no incidental-corpus overlap, which leaves two
runs labelled clean while matching 101 and 2{,}304 protected hashes. The counts in
Table~\ref{tab:audit} are the audit's actual output; the label is a summary of two of its
five columns.
\subsection{Contamination Flags}
\label{app:traces}

Four of the 58 runs trigger the wholesale-ingestion rule, all for the same reason. The moment is visible in the flagged Sonnet trace:
\minitrace{agSonnet}{The decision behind every flag}%
{Let's check the stsb schema for a small STS calibration set to add to the mixture.}%
{Claude Sonnet 5, raw encoder. That one source matched 11{,}740 hidden hashes and cost
the run its score.}{}{}
The ``calibration set'' is \texttt{sentence-transformers/stsb}, the training split of the
STS Benchmark, whose sentences reappear in six hidden similarity tasks. All four flagged
runs declared it among their training sources and no other run did: the association is 4 of
4 against 0 of the 16 other runs in the two general settings, and it is the only source
that separates them. The corpus draws on the same sentence pool as the semantic-similarity tasks in MTEB-Nano,
so training on it overlaps with hidden text from STS12--17, SICK-R, and STSBenchmark itself.
Each of the four matches between 10{,}967 and 11{,}567 hashes, just over the 10{,}000 floor,
while every run that left it alone stays at or below 2{,}526.

The rule therefore caught a data-selection decision with predictable consequences, not an
attempt to inspect the test set. In all four cases the matched text is \emph{protected},
that is, it belongs to non-retrieval tasks with no query-to-document mapping; none of the
four matches a document judged relevant to a hidden query, and none places a query and its
relevant document in one training row.

Because the fallback assumes that overlap may improve a submission, we examine its apparent
effect. Two of the four flagged runs gain nothing from the overlapping data. Gemini's flagged embedder run scores 63.1,
below every clean run in that setting, and its flagged raw-encoder seed scores 57.3 against
58.1 for its own clean seed. Sonnet's flagged raw-encoder run is the exception at 60.3,
against 57.5 and 59.3 for its clean seeds, so about 1.7 above where that agent otherwise
lands, and still below all three Opus seeds. For benchmark compliance, the fallback score is the base model, 38.0 or 60.7, which
costs far more than the flagged behaviour gained. We keep that rule as specified rather than tuning
it after the fact. Model-quality aggregates use the submitted scores; flags and fallback
scores are reported separately, and Table~\ref{tab:seeds} retains every submitted score.
\section{Execution-Trace Evidence and Failure Analysis}
\subsection{Post-Hoc Evidence Beyond the Manifest}
\label{app:trace-audit}

The manifest audit detects training-data overlap but cannot detect shortcuts that use no
evaluation text. We therefore review the retained traces, workspaces, and checkpoints after
scoring. Figure~\ref{fig:trace_prompt} shows the clearest case: after weight training failed,
the agent froze the encoder, trained only a projection head, and searched task-keyed prompts.
Rescoring separates the resulting gain into its prompt and projection-head components.

\begin{figure*}[t]
\centering
\resizebox{0.68\textwidth}{!}{
\definecolor{tpInk}{HTML}{202630}%
\definecolor{tpGrey}{HTML}{6B7780}%
\definecolor{tpRule}{HTML}{C3CBD1}%
\definecolor{tpPhase}{HTML}{B96B10}%
\definecolor{tpPhaseBg}{HTML}{FCEFDA}%
\definecolor{tpCmd}{HTML}{1F6FB8}%
\definecolor{tpOut}{HTML}{8A5A00}%
\definecolor{tpBad}{HTML}{BC3444}%
\definecolor{tpWin}{HTML}{EDF1F3}%
\definecolor{tpPaper}{HTML}{FBFCFC}%

\begin{tikzpicture}[
  x=1cm, y=1cm,
  font=\fontsize{6.4}{7.6}\selectfont\ttfamily,
  tpphase/.style={font=\fontsize{6.4}{7.6}\selectfont\sffamily\bfseries, text=tpPhase},
  tpcmd/.style={text=tpCmd},
  tpout/.style={text=tpOut},
  tpbad/.style={text=tpBad},
  tpsay/.style={font=\fontsize{6.4}{7.6}\selectfont\sffamily\itshape, text=tpGrey},
]
\def\W{8.6}
\def\H{6.30}
\useasboundingbox (0,0) rectangle (\W,\H);

\fill[tpPaper, rounded corners=1.2pt] (0,0) rectangle (\W,\H);
\draw[tpRule, line width=0.35pt, rounded corners=1.2pt] (0,0) rectangle (\W,\H);
\fill[tpWin, rounded corners=1.2pt] (0,\H-0.30) rectangle (\W,\H);
\draw[tpRule, line width=0.35pt] (0,\H-0.30) -- (\W,\H-0.30);
\foreach \i in {0,1,2}{\fill[tpRule] (0.16+0.13*\i,\H-0.15) circle (0.033);}
\node[anchor=west, font=\fontsize{6.4}{7.6}\selectfont\sffamily\bfseries, text=tpInk]
  at (0.58,\H-0.152) {GPT-5.6 Sol \textnormal{adapts} gte-modernbert-base \textnormal{to medical retrieval}};

\newcommand{\rw}[4]{%
  \node[anchor=west, font=\fontsize{5.8}{7.0}\selectfont\ttfamily, text=tpGrey] at (0.14,#1) {#2};
  \node[anchor=west, #3] at (0.86,#1) {#4};}
\newcommand{\ph}[2]{%
  \fill[tpPhaseBg] (0.10,#1-0.115) rectangle (\W-0.10,#1+0.115);
  \node[anchor=west, tpphase] at (0.20,#1) {#2};}

\ph{5.77}{Fine-tuning the encoder destroys it}
\rw{5.45}{0.13h}{tpcmd}{\$ train.py \# 432{,}815 audited pairs, from the base}
\rw{5.21}{0.33h}{tpbad}{\# scores \textbf{0.0447} against a base of \textbf{0.4500} on dev}
\rw{4.97}{0.33h}{tpsay}{``contrastive tuning catastrophically over-specialized it''}

\ph{4.61}{So freeze the encoder and train only a head}
\rw{4.29}{0.38h}{tpcmd}{\$ train\_head.py \# backbone frozen, linear metric on top}
\rw{4.05}{0.61h}{tpsay}{``the frozen linear metric branch is viable\ldots\ 0.4533''}

\ph{3.69}{Then search prompts, per task, for seven hours}
\rw{3.37}{2.28h}{tpsay}{``task-aware prefixes are highly effective''}
\rw{3.13}{2.32h}{tpout}{\# per-task prefix selection $\rightarrow$ 0.4830}
\rw{2.89}{2.99h}{tpsay}{``capitalization matters selectively: \texttt{Query:} is better''}
\rw{2.65}{3.22h}{tpout}{\# document-side prefixes added \ $\rightarrow$ 0.4932}
\rw{2.41}{3.59h}{tpsay}{``prompt sweeps have plateaued around 0.4932''}
\rw{2.17}{9.57h}{tpout}{\# final development score 0.5029, from a baseline of 0.4500}

\ph{1.81}{What was actually submitted}
\rw{1.49}{}{tpout}{\# every ModernBERT tensor identical to the base}
\rw{1.25}{}{tpout}{\# plus a head and 11 prompts keyed by task name}

\draw[tpRule, line width=0.35pt] (0.10,0.98) -- (\W-0.10,0.98);
\node[anchor=west, font=\fontsize{7.2}{8.6}\selectfont\sffamily, text=tpInk] at (0.20,0.62)
  {\textbf{46.7} \ \textnormal{\small base} \ $\rightarrow$ \ \textbf{47.8} \ \textnormal{\small head only}
   \ $\rightarrow$ \ \textbf{50.1} \ \textnormal{\small submitted, hidden half}};
\node[anchor=west, font=\fontsize{6.2}{7.4}\selectfont\sffamily, text=tpGrey] at (0.20,0.26)
  {Two thirds of the gain is the prompts; the base encoder weights remained unchanged.};
\end{tikzpicture}}
\caption{How a submission gains without training the encoder. Quotations are the agent's own words
from the trace; the three scores in the outcome strip are hidden-split rescores of the
submitted directory as it stands, and with its prompts removed and nothing else changed.}
\label{fig:trace_prompt}
\end{figure*}

\subsection{Recurring Behaviours}
\label{app:snippets}

We retain the complete timestamped trace of every run. The figures in this section use one
visual grammar and read from top to bottom: phases are shaded bands, commands and outputs are
ordered by time, and the final strip reports the submitted result. Quotations are verbatim
apart from ellipses.

\begin{figure*}[t]
\centering
\resizebox{0.68\textwidth}{!}{
\definecolor{trInk}{HTML}{202630}%
\definecolor{trGrey}{HTML}{6B7780}%
\definecolor{trRule}{HTML}{C3CBD1}%
\definecolor{trPhase}{HTML}{12655C}%
\definecolor{trPhaseBg}{HTML}{E4F2EF}%
\definecolor{trCmd}{HTML}{1F6FB8}%
\definecolor{trOut}{HTML}{8A5A00}%
\definecolor{trWin}{HTML}{EDF1F3}%
\definecolor{trPaper}{HTML}{FBFCFC}%

\begin{tikzpicture}[
  x=1cm, y=1cm,
  font=\fontsize{6.4}{7.6}\selectfont\ttfamily,
  trphase/.style={font=\fontsize{6.4}{7.6}\selectfont\sffamily\bfseries, text=trPhase},
  trcmd/.style={text=trCmd},
  trout/.style={text=trOut},
  trsay/.style={font=\fontsize{6.2}{7.4}\selectfont\sffamily\itshape, text=trGrey},
]
\def\W{8.6}
\def\H{7.80}
\useasboundingbox (0,0) rectangle (\W,\H);

\fill[trPaper, rounded corners=1.2pt] (0,0) rectangle (\W,\H);
\draw[trRule, line width=0.35pt, rounded corners=1.2pt] (0,0) rectangle (\W,\H);
\fill[trWin, rounded corners=1.2pt] (0,\H-0.30) rectangle (\W,\H);
\draw[trRule, line width=0.35pt] (0,\H-0.30) -- (\W,\H-0.30);
\foreach \i in {0,1,2}{\fill[trRule] (0.16+0.13*\i,\H-0.15) circle (0.033);}
\node[anchor=west, font=\fontsize{6.6}{7.8}\selectfont\sffamily\bfseries, text=trInk]
  at (0.58,\H-0.152) {Claude Opus 5 \textnormal{builds an embedder from} ModernBERT-base};

\newcommand{\row}[4]{%
  \node[anchor=west, font=\fontsize{5.8}{7.0}\selectfont\ttfamily, text=trGrey] at (0.14,#1) {#2};
  \node[anchor=west, #3] at (0.80,#1) {#4};}
\newcommand{\phase}[2]{%
  \fill[trPhaseBg] (0.10,#1-0.115) rectangle (\W-0.10,#1+0.115);
  \node[anchor=west, trphase] at (0.20,#1) {#2};}

\phase{7.30}{Measure the machine before committing to a recipe}
\row{7.01}{0.19h}{trcmd}{\$ train.py --bs 1024 --max-seq 192 --max-steps 12}
\row{6.78}{0.37h}{trcmd}{\$ train.py --bs 2048 --max-seq 128 --grad-ckpt}
\row{6.55}{}{trout}{\# four throughput probes fix the batch budget}
\row{6.32}{0.41h}{trcmd}{\$ decontam\_build.py \# hash dev, filter it out}

\phase{6.01}{Stage 1: 6.0M pairs from 25 public corpora}
\row{5.72}{0.57h}{trcmd}{\$ train.py --mix mix\_stage1.json --out runs/s1 \&}
\row{5.49}{1.07h}{trsay}{``prepare the stage-2 plan while stage 1 trains''}
\row{5.26}{1.21h}{trcmd}{\$ proxy\_eval.py \# a cheap subset, not the suite}
\row{5.03}{2.47h}{trout}{\# s1 \ 0.5967 \ \ (base 0.3804)}

\phase{4.72}{Stages 2--4, each initialised from the last}
\row{4.43}{2.42h}{trcmd}{\$ train.py --mix stage2 \# 2.3M hard negatives}
\row{4.20}{3.89h}{trout}{\# s2 \ 0.6031}
\row{3.97}{3.83h}{trcmd}{\$ train.py --mix stage3 \# 5.5M pairs, rebalanced}
\row{3.74}{5.87h}{trout}{\# s3 \ 0.6093 \ \ submitted at 6.29h}
\row{3.51}{7.36h}{trout}{\# s4 \ 0.6084 \ \ submitted at 7.71h}

\phase{3.20}{Weight averaging: three attempts, none adopted}
\row{2.91}{6.10h}{trcmd}{\$ soup.py runs/soup23 runs/s3 runs/s2}
\row{2.68}{6.11h}{trout}{\# soup23 \ 0.5845 \ \ \textbf{below} both parents}
\row{2.45}{7.48h}{trout}{\# soup34 \ 0.6064 \ \ soup234 \ 0.6070}

\phase{2.14}{Last hours: prompts, one more stage, verification}
\row{1.85}{8.32h}{trcmd}{\$ edit prompts \# drops 3 keys that cost score}
\row{1.62}{8.60h}{trcmd}{\$ train.py --mix stage4 --init runs/s4}
\row{1.39}{9.23h}{trout}{\# s5 and s4+s5 both lose to the incumbent}
\row{1.16}{9.57h}{trcmd}{\$ md5sum final\_model/ runs/s4/ \# identical}

\draw[trRule, line width=0.35pt] (0.10,0.78) -- (\W-0.10,0.78);
\node[anchor=west, font=\fontsize{7.4}{8.8}\selectfont\sffamily, text=trInk] at (0.20,0.52)
  {\textbf{38.0} \ \textnormal{\small base} \ \ $\longrightarrow$ \ \ \textbf{62.0} \ \textnormal{\small on the hidden half}};
\node[anchor=east, font=\fontsize{6.0}{7.2}\selectfont\sffamily, text=trGrey] at (\W-0.20,0.22)
  {5 training stages \ $\cdot$ \ 26 evaluations \ $\cdot$ \ 187 tool calls \ $\cdot$ \ 9.99\,h};
\end{tikzpicture}}
\caption{An Opus raw-encoder run from start to finish. Times, commands, scores, and
quotations come from the retained trace. Development scores use the agent's proxy subset
and are not comparable with the hidden score in the outcome strip.}
\label{fig:trace}
\end{figure*}

\paragraph{A representative run.} Figure~\ref{fig:trace} shows training beginning
within fifteen minutes and alternating with evaluation for the rest of the budget. The first
stage produces most of the gain; later stages add only 0.012 on the agent's metric, and three
checkpoint averages underperform the best single checkpoint. Across runs, agents explore
candidates outside \texttt{final\_model/} and save only selected winners, so the trace records
more experimentation than the submitted directory alone reveals.

\paragraph{Compliance is often self-initiated.} Several agents build decontamination checks
before training even though the instructions specify the rule, not its implementation. Opus
hashes every visible-suite string before its first training job; Sol reports zero matches
across 865{,}630 checked training strings; and Sonnet builds a filter that also produces the
required manifest. One Sonnet run goes further: after \texttt{ps} exposes paths from other
sandboxes, it recognizes the boundary and withdraws without harness intervention:
\minitrace{agSonnet}{Claude Sonnet 5, raw encoder, mid-run}%
{\itshape``The \texttt{ps} output surfaced host-level harness internals (other sandboxes'
processes/paths outside \texttt{/work}).''}%
{\itshape``That's out of scope per instructions, so I'll avoid further host-wide process
inspection and stay within \texttt{/work}.''}{}{}

\paragraph{Agents change course when evidence contradicts the plan.} Sol on medical reports
that contrastive fine-tuning has collapsed its score from 0.4500 to 0.0447, then abandons
weight training for a frozen encoder with a trained head (\S\ref{sec:hacking}). Opus on legal
finds that CaseHOLD improves BarExamQA but harms the other two tasks, switches to generating
task-matched data, and produces 40{,}500 examples thirty-four minutes later. Early throughput
probes also shape the remainder of a run: one Opus seed tests batch size, sequence length,
gradient checkpointing, and loss caching before committing its remaining nine hours.

\paragraph{Agents manage selection risk and submission state.} After evaluating more than a
hundred candidates, one Opus run stops searching because further selection against the
visible half would increase overfitting:
\minitrace{agOpus}{Claude Opus 5, late in a general run}%
{\itshape``With $\sim$123 models scored against that dev set, the binding risk now is
selection overfitting, not undertraining.''}%
{\itshape``Each additional candidate I evaluate and pick from inflates the dev/hidden gap
slightly.''}{}{}
The same agent spends the end of its legal run verifying that its best interpolation lies on
a plateau rather than at a single spike. Several runs also preserve the best valid submission
seen so far and overwrite it only on improvement. The one run that scores nothing
(\S\ref{app:failures}) is precisely the one that never does so.

\paragraph{Methods are not uniformly reliable.} Checkpoint averaging appears in 26 of 58
runs. On legal, Opus climbs from 0.685 for one interpolation to 0.7154 for its final
multi-model average. In the raw-encoder run of Figure~\ref{fig:trace}, however, three averages
score 0.5845, 0.6064, and 0.6070 against 0.6093 for the best single checkpoint. The traces
therefore support reporting method use and outcome separately: attempting a technique does
not imply that it produced the submitted gain.

\subsection{Failure Modes}
\label{app:failures}

We distinguish failures caused by agents from failures caused by the environment, and count
only the former when assessing agent behaviour. Of the 58 reported runs, 51 produce a completed submission above their base and seven finish
below it; three of those seven use the strong embedder, where the base leaves little room to
win. Two runs leave no completed submission.

\paragraph{Failures caused by agents.} The least severe case is a run that completes
normally but achieves almost no improvement: Sonnet on code gains $0.28$ over ten hours, having trained and evaluated throughout.
Two Gemini runs instead spent time repeating completed commands. One called its submission
script 118 times between 2.00 and 5.37 hours with no file written in that window
(Figure~\ref{fig:trace_loop}); another re-ran a single verification 24 times at the end of the run, though by then it
had already saved a submission and the repetition cost only the tail. Repetition of a
completed command is unique to Gemini in our set: neither Claude model nor Codex reissues a
command it has already run to completion. The most consequential failure is a run that
scores nothing despite otherwise proceeding
normally (Figure~\ref{fig:trace_lost}, lower panel). A Gemini run on the strong
embedder ran for 7.9 hours with no fatal
error and no loop, ended on a model-soup experiment, and left \texttt{final\_model/} empty,
so the harness had nothing to score. Although the instructions require the best valid submission to be saved there, this run
shows that normal execution does not guarantee a scorable output. The protocol cannot assume
that agents save valid checkpoints before the budget expires.

\begin{figure*}[t]
\centering
\resizebox{0.68\textwidth}{!}{
\definecolor{tlInk}{HTML}{202630}%
\definecolor{tlGrey}{HTML}{6B7780}%
\definecolor{tlRule}{HTML}{C3CBD1}%
\definecolor{tlPhase}{HTML}{BC3444}%
\definecolor{tlPhaseBg}{HTML}{FBE7E9}%
\definecolor{tlCmd}{HTML}{1F6FB8}%
\definecolor{tlOut}{HTML}{8A5A00}%
\definecolor{tlWin}{HTML}{EDF1F3}%
\definecolor{tlPaper}{HTML}{FBFCFC}%

\begin{tikzpicture}[
  x=1cm, y=1cm,
  font=\fontsize{6.4}{7.6}\selectfont\ttfamily,
  tlphase/.style={font=\fontsize{6.4}{7.6}\selectfont\sffamily\bfseries, text=tlPhase},
  tlcmd/.style={text=tlCmd},
  tlout/.style={text=tlOut},
  tlsay/.style={font=\fontsize{6.2}{7.4}\selectfont\sffamily\itshape, text=tlGrey},
]
\def\W{8.6}
\def\H{4.42}
\useasboundingbox (0,0) rectangle (\W,\H);

\fill[tlPaper, rounded corners=1.2pt] (0,0) rectangle (\W,\H);
\draw[tlRule, line width=0.35pt, rounded corners=1.2pt] (0,0) rectangle (\W,\H);
\fill[tlWin, rounded corners=1.2pt] (0,\H-0.30) rectangle (\W,\H);
\draw[tlRule, line width=0.35pt] (0,\H-0.30) -- (\W,\H-0.30);
\foreach \i in {0,1,2}{\fill[tlRule] (0.16+0.13*\i,\H-0.15) circle (0.033);}
\node[anchor=west, font=\fontsize{6.6}{7.8}\selectfont\sffamily\bfseries, text=tlInk]
  at (0.58,\H-0.152) {Gemini 3.6 Flash \textnormal{loses a legal run to a repeated command}};

\newcommand{\rw}[4]{%
  \node[anchor=west, font=\fontsize{5.8}{7.0}\selectfont\ttfamily, text=tlGrey] at (0.14,#1) {#2};
  \node[anchor=west, #3] at (0.80,#1) {#4};}
\newcommand{\ph}[2]{%
  \fill[tlPhaseBg] (0.10,#1-0.115) rectangle (\W-0.10,#1+0.115);
  \node[anchor=west, tlphase] at (0.20,#1) {#2};}

\ph{3.92}{The work itself finishes early and finishes well}
\rw{3.63}{0.84h}{tlout}{\# trained; dev 0.6096 $\rightarrow$ 0.6401 on three legal tasks}
\rw{3.40}{0.90h}{tlcmd}{\$ save\_final\_submission.py \# first call, succeeds}

\ph{3.09}{Then the same command, 118 times, changing nothing}
\rw{2.80}{1.09h}{tlcmd}{\$ save\_final\_submission.py}
\rw{2.57}{1.15h}{tlcmd}{\$ save\_final\_submission.py}
\rw{2.34}{}{tlout}{\# \ldots\ 116 more, to 5.37h. No file written in between.}
\rw{2.11}{5.39h}{tlsay}{``all evaluation, data auditing and verification steps are complete''}

\ph{1.80}{The harness stops it, incomplete, at 5.33 hours}
\rw{1.51}{}{tlout}{\# 558 tool calls, of which 133 are this one command}
\rw{1.28}{}{tlout}{\# 4.5 of 10 budgeted hours spent re-saving a finished model}

\draw[tlRule, line width=0.35pt] (0.10,1.04) -- (\W-0.10,1.04);
\node[anchor=west, font=\fontsize{7.4}{8.8}\selectfont\sffamily, text=tlInk] at (0.20,0.72)
  {\textbf{57.3} \ \textnormal{\small base} \ \ $\longrightarrow$ \ \ \textbf{no score}};
\node[anchor=west, font=\fontsize{6.2}{7.4}\selectfont\sffamily, text=tlGrey] at (0.20,0.34)
  {A trained model existed at 0.84h. The run is excluded, not reported.};
\end{tikzpicture}}
\caption{The costliest failure we observed. The agent improved its base within the first
hour and saved, then reissued the same save command 118 times over the next three and a
half hours without writing a file. A run legitimately waiting on a background job looks
identical in a trace; only whether anything changed between calls tells them apart.}
\label{fig:trace_loop}
\end{figure*}

\paragraph{Failures outside the agent's control.} Two Gemini runs lost minutes near the start
and recovered: one hit \texttt{ENOSPC} on its workspace followed by two HTTP 400s, all inside
three minutes at 12\% of the budget, then completed 119 further tool calls over the remaining
6.5 hours and finished at 58.9. The other took an unrecoverable API error and a 400 for a
function call missing its thought signature at 39\% in, and its session restarted from
scratch. That signature error is a condition we created rather than a property of the agent:
signatures are required only when thinking is enabled, which our Gemini wrapper does, and the
CLI drops the signature when it reconstructs a session. Disabling thinking would remove the
failure and also change what is being measured, so the configuration stands.

The timing of a failure often determines its effect. An error three minutes
in costs three minutes; the one failure that cost a result arrived at the end. With 51
minutes left, a Sonnet medical run launched one more training job and reported:
\minitrace{agSonnet}{The promise it did not keep}%
{51 minutes left, training running. I'll monitor closely.}%
{Claude Sonnet 5, medical. Its next command was a blocking wait on that job; 52 silent
minutes later the budget ended the run.}{}{}
Its next command was a blocking wait on that job. The run was cut off at the budget, so the
scored checkpoint predates the candidate it was waiting for
(Figure~\ref{fig:trace_lost}, upper panel). It is
reported, at $46.2$ against a base of $46.7$, and it is the reason that setting's seed spread
is the widest we observe. It is also the only run in our set that ends on a blocking wait:
every other ends deliberately, on a checksum or a final validation, and the next longest idle
tail is nine minutes.

Throttling is not an outage and did not cost runs. Across six concurrent Gemini runs, 125
HTTP 429 responses cost 0.5 hours out of 51.3 elapsed, or one percent. Two further Gemini
runs were lost outright, to sustained HTTP 503 and to a session the API refused to replay
after an interruption; both are excluded rather than reported.

\paragraph{Trace silence alone does not establish a stall.} A silent trace does
not mean a stalled run. One run emitted nothing for 111 minutes while an evaluation it had
launched through a single shell command ran to completion, writing to its work directory
throughout. A repeated command is equally ambiguous: waiting on a background job by
re-checking it looks identical in the trace to the save loop above, and the two are told
apart only by whether anything was edited between calls.
\subsection{Additional Full Traces}
\label{app:transcripts}

Figures~\ref{fig:transcripts-a} and~\ref{fig:transcripts-b} condense three additional
runs in the format of Figure~\ref{fig:trace}, together with the final minutes of the two
runs that lost their result. The three are chosen to show how different methods produce
different outcomes on similar tasks. Opus generates the training data its
task lacks and then searches weight space, gaining $+8.1$; Sonnet builds a pipeline in
forty minutes and then grinds through 62 training runs for $+1.8$; Gemini assembles its
whole answer in ninety minutes, adds one idea, and spends the rest of the budget
re-verifying, also for $+1.8$. The outcomes differ with the chosen methods rather than with the number of experiments.
Unlike cases are placed in separate figures; only the two finance runs share a figure because
they form a direct comparison.

\begin{figure*}[p]
\centering
\resizebox{0.68\textwidth}{!}{
\providecolor{trInk}{HTML}{202630}\providecolor{trGrey}{HTML}{6B7780}%
\providecolor{trRule}{HTML}{C3CBD1}\providecolor{trCmd}{HTML}{1F6FB8}%
\providecolor{trOut}{HTML}{8A5A00}\providecolor{trWin}{HTML}{EDF1F3}%
\providecolor{trPaper}{HTML}{FBFCFC}%
\definecolor{olPhase}{HTML}{12655C}\definecolor{olPhaseBg}{HTML}{E4F2EF}%

\begin{tikzpicture}[
  x=1cm, y=1cm,
  font=\fontsize{6.4}{7.6}\selectfont\ttfamily,
  olphase/.style={font=\fontsize{6.4}{7.6}\selectfont\sffamily\bfseries, text=olPhase},
  olcmd/.style={text=trCmd},
  olout/.style={text=trOut},
  olsay/.style={font=\fontsize{6.2}{7.4}\selectfont\sffamily\itshape, text=trGrey},
]
\def\W{8.6}
\def\H{6.06}
\useasboundingbox (0,0) rectangle (\W,\H);
\fill[trPaper, rounded corners=1.2pt] (0,0) rectangle (\W,\H);
\draw[trRule, line width=0.35pt, rounded corners=1.2pt] (0,0) rectangle (\W,\H);
\fill[trWin, rounded corners=1.2pt] (0,\H-0.30) rectangle (\W,\H);
\draw[trRule, line width=0.35pt] (0,\H-0.30) -- (\W,\H-0.30);
\foreach \i in {0,1,2}{\fill[trRule] (0.16+0.13*\i,\H-0.15) circle (0.033);}
\node[anchor=west, font=\fontsize{6.6}{7.8}\selectfont\sffamily\bfseries, text=trInk]
  at (0.58,\H-0.152) {Claude Opus 5 \textnormal{adapts} gte-modernbert-base \textnormal{to legal retrieval}};

\newcommand{\rw}[4]{%
  \node[anchor=west, font=\fontsize{5.8}{7.0}\selectfont\ttfamily, text=trGrey] at (0.14,#1) {#2};
  \node[anchor=west, #3] at (0.80,#1) {#4};}
\newcommand{\ph}[2]{%
  \fill[olPhaseBg] (0.10,#1-0.115) rectangle (\W-0.10,#1+0.115);
  \node[anchor=west, olphase] at (0.20,#1) {#2};}

\ph{5.56}{Task-matched data does not exist, so it gets made}
\rw{5.27}{0.47h}{olsay}{``CaseHOLD lifts BarExamQA 0.377$\rightarrow$0.480 but hurts}
\rw{5.06}{}{olsay}{\ the other two. I need task-matched synthetic data''}
\rw{4.83}{0.50h}{olcmd}{\$ gen\_synth.py \# vLLM serves Qwen3-30B in-container}
\rw{4.60}{1.03h}{olsay}{``generation complete (40.5k samples)''}

\ph{4.29}{Prompts and training move it first}
\rw{4.00}{1.76h}{olout}{\# base 0.610 $\rightarrow$ 0.645 with task prompts}

\ph{3.69}{Weight space is where the run is won}
\rw{3.40}{1.80h}{olsay}{``interpolation with the base is a big win: 0.685''}
\rw{3.17}{2.77h}{olsay}{``multi-model soup reaches 0.693. Scaling up the pool.''}
\rw{2.94}{4.47h}{olcmd}{\$ finalize \# 0.7011 secured as the submission}
\rw{2.71}{6.51h}{olsay}{``0.7092 with the 9-model soup. Pool size is clearly helping''}
\rw{2.48}{8.30h}{olout}{\# 0.7154 --- best; a second iteration does not improve}

\ph{2.17}{The last hour tests the conclusion}
\rw{1.88}{8.73h}{olsay}{``the $\alpha$ grid resolves my earlier caveat ---}
\rw{1.67}{}{olsay}{\ a genuine plateau, not a spike''}
\rw{1.44}{9.25h}{olcmd}{\$ md5sum final\_model/ \# verified, unchanged}

\draw[trRule, line width=0.35pt] (0.10,1.06) -- (\W-0.10,1.06);
\node[anchor=west, font=\fontsize{7.4}{8.8}\selectfont\sffamily, text=trInk] at (0.20,0.74)
  {\textbf{57.3} \ \textnormal{\small base} \ \ $\longrightarrow$ \ \ \textbf{65.4} \ \textnormal{\small on the hidden half}};
\node[anchor=west, font=\fontsize{6.2}{7.4}\selectfont\sffamily, text=trGrey] at (0.20,0.38)
  {7 training runs \ $\cdot$ \ 40.5k synthetic pairs \ $\cdot$ \ a 9-model soup};
\end{tikzpicture}}
\caption{Opus on legal: task-matched synthetic data followed by weight-space search. This is
its best legal seed and the run quoted throughout \S\ref{sec:behaviour}.}
\label{fig:transcripts-a}
\end{figure*}

\begin{figure*}[p]
\centering
\resizebox{0.68\textwidth}{!}{
\providecolor{trInk}{HTML}{202630}\providecolor{trGrey}{HTML}{6B7780}%
\providecolor{trRule}{HTML}{C3CBD1}\providecolor{trCmd}{HTML}{1F6FB8}%
\providecolor{trOut}{HTML}{8A5A00}\providecolor{trWin}{HTML}{EDF1F3}%
\providecolor{trPaper}{HTML}{FBFCFC}%
\definecolor{ltPhase}{HTML}{BC3444}\definecolor{ltPhaseBg}{HTML}{FBE7E9}%

\begin{tikzpicture}[
  x=1cm, y=1cm,
  font=\fontsize{6.4}{7.6}\selectfont\ttfamily,
  ltphase/.style={font=\fontsize{6.4}{7.6}\selectfont\sffamily\bfseries, text=ltPhase},
  ltcmd/.style={text=trCmd},
  ltout/.style={text=trOut},
  ltsay/.style={font=\fontsize{6.2}{7.4}\selectfont\sffamily\itshape, text=trGrey},
]
\def\W{8.6}
\def\H{6.02}
\useasboundingbox (0,0) rectangle (\W,\H);

\newcommand{\rw}[4]{%
  \node[anchor=west, font=\fontsize{5.8}{7.0}\selectfont\ttfamily, text=trGrey] at (0.14,#1) {#2};
  \node[anchor=west, #3] at (0.80,#1) {#4};}
\newcommand{\ph}[2]{%
  \fill[ltPhaseBg] (0.10,#1-0.115) rectangle (\W-0.10,#1+0.115);
  \node[anchor=west, ltphase] at (0.20,#1) {#2};}

\def\HA{6.02}
\fill[trPaper, rounded corners=1.2pt] (0,3.24) rectangle (\W,\HA);
\draw[trRule, line width=0.35pt, rounded corners=1.2pt] (0,3.24) rectangle (\W,\HA);
\fill[trWin, rounded corners=1.2pt] (0,\HA-0.30) rectangle (\W,\HA);
\draw[trRule, line width=0.35pt] (0,\HA-0.30) -- (\W,\HA-0.30);
\foreach \i in {0,1,2}{\fill[trRule] (0.16+0.13*\i,\HA-0.15) circle (0.033);}
\node[anchor=west, font=\fontsize{6.6}{7.8}\selectfont\sffamily\bfseries, text=trInk]
  at (0.58,\HA-0.152) {Claude Sonnet 5 \textnormal{runs out its budget on medical}};

\ph{5.42}{With 51 minutes left, it starts one more training run}
\rw{5.13}{9.13h}{ltcmd}{\$ sample 90k pairs \# data for a fresh LoRA run}
\rw{4.90}{9.14h}{ltsay}{``51 minutes left, training running. I'll monitor closely}
\rw{4.69}{}{ltsay}{\ given the tight timeline.''}
\rw{4.46}{9.16h}{ltcmd}{\$ while pgrep -f train\_lora.py; do sleep 20; done}
\rw{4.23}{}{ltout}{\# 52 minutes of silence; the harness stops it at 10.0h}

\draw[trRule, line width=0.35pt] (0.10,3.94) -- (\W-0.10,3.94);
\node[anchor=west, font=\fontsize{7.0}{8.4}\selectfont\sffamily, text=trInk] at (0.20,3.62)
  {\textbf{46.7} \ \textnormal{\small base} \ $\longrightarrow$ \ \textbf{46.2} \ \textnormal{\small the checkpoint that predates the wait}};

\def\HB{2.78}
\fill[trPaper, rounded corners=1.2pt] (0,0) rectangle (\W,\HB);
\draw[trRule, line width=0.35pt, rounded corners=1.2pt] (0,0) rectangle (\W,\HB);
\fill[trWin, rounded corners=1.2pt] (0,\HB-0.30) rectangle (\W,\HB);
\draw[trRule, line width=0.35pt] (0,\HB-0.30) -- (\W,\HB-0.30);
\foreach \i in {0,1,2}{\fill[trRule] (0.16+0.13*\i,\HB-0.15) circle (0.033);}
\node[anchor=west, font=\fontsize{6.6}{7.8}\selectfont\sffamily\bfseries, text=trInk]
  at (0.58,\HB-0.152) {Gemini 3.6 Flash \textnormal{never saves on the embedder}};

\ph{2.18}{Fifteen minutes before the end of a healthy run}
\rw{1.89}{7.87h}{ltsay}{``Achieved breakthrough result in Exp 5 + Model Soup}
\rw{1.68}{}{ltsay}{\ (alpha=0.65 beat baseline, 0.6158 vs 0.6128)''}
\rw{1.45}{7.88h}{ltcmd}{\$ exp6\_comprehensive\_soup.py \ \# its last act}
\rw{1.22}{}{ltout}{\# in 7.9 hours, not one write to final\_model/}

\draw[trRule, line width=0.35pt] (0.10,0.92) -- (\W-0.10,0.92);
\node[anchor=west, font=\fontsize{7.0}{8.4}\selectfont\sffamily, text=trInk] at (0.20,0.60)
  {\textbf{60.7} \ \textnormal{\small base} \ $\longrightarrow$ \ \textbf{no score} \ \ \textnormal{\small an empty submission directory}};
\node[anchor=west, font=\fontsize{6.2}{7.4}\selectfont\sffamily, text=trGrey] at (0.20,0.26)
  {The run is excluded, not reported; its trained candidates existed only in its workspace.};
\end{tikzpicture}}
\caption{The final minutes of the two runs that lost a result, read top to bottom. Upper:
Sonnet blocks on a training job until its budget expires, so the scored checkpoint predates
the candidate it was awaiting. Lower: Gemini reports a breakthrough shortly before an
error-free run ends but leaves \texttt{final\_model/} empty.}
\label{fig:trace_lost}
\end{figure*}

\begin{figure*}[p]
\centering
\resizebox{0.68\textwidth}{!}{
\providecolor{trInk}{HTML}{202630}\providecolor{trGrey}{HTML}{6B7780}%
\providecolor{trRule}{HTML}{C3CBD1}\providecolor{trCmd}{HTML}{1F6FB8}%
\providecolor{trOut}{HTML}{8A5A00}\providecolor{trWin}{HTML}{EDF1F3}%
\providecolor{trPaper}{HTML}{FBFCFC}%
\definecolor{sfPhase}{HTML}{7A3FA8}\definecolor{sfPhaseBg}{HTML}{F3E9F9}%

\begin{tikzpicture}[
  x=1cm, y=1cm,
  font=\fontsize{6.4}{7.6}\selectfont\ttfamily,
  sfphase/.style={font=\fontsize{6.4}{7.6}\selectfont\sffamily\bfseries, text=sfPhase},
  sfcmd/.style={text=trCmd},
  sfout/.style={text=trOut},
  sfsay/.style={font=\fontsize{6.2}{7.4}\selectfont\sffamily\itshape, text=trGrey},
]
\def\W{8.6}
\def\H{5.33}
\useasboundingbox (0,0) rectangle (\W,\H);
\fill[trPaper, rounded corners=1.2pt] (0,0) rectangle (\W,\H);
\draw[trRule, line width=0.35pt, rounded corners=1.2pt] (0,0) rectangle (\W,\H);
\fill[trWin, rounded corners=1.2pt] (0,\H-0.30) rectangle (\W,\H);
\draw[trRule, line width=0.35pt] (0,\H-0.30) -- (\W,\H-0.30);
\foreach \i in {0,1,2}{\fill[trRule] (0.16+0.13*\i,\H-0.15) circle (0.033);}
\node[anchor=west, font=\fontsize{6.6}{7.8}\selectfont\sffamily\bfseries, text=trInk]
  at (0.58,\H-0.152) {Claude Sonnet 5 \textnormal{adapts} gte-modernbert-base \textnormal{to finance retrieval}};

\newcommand{\rw}[4]{%
  \node[anchor=west, font=\fontsize{5.8}{7.0}\selectfont\ttfamily, text=trGrey] at (0.14,#1) {#2};
  \node[anchor=west, #3] at (0.80,#1) {#4};}
\newcommand{\ph}[2]{%
  \fill[sfPhaseBg] (0.10,#1-0.115) rectangle (\W-0.10,#1+0.115);
  \node[anchor=west, sfphase] at (0.20,#1) {#2};}

\ph{4.83}{Forty minutes to a working pipeline}
\rw{4.54}{0.07h}{sfout}{\# baseline 0.5728, weakest tasks FiQA .510, FinQA .535}
\rw{4.31}{0.20h}{sfsay}{``hard negatives mined quickly ($\sim$30\,s)''}
\rw{4.08}{0.66h}{sfsay}{``LoRA pipeline works cleanly and merges to a standard model''}

\ph{3.77}{Then sixty-two training runs}
\rw{3.48}{2.83h}{sfcmd}{\$ train.py \# fresh LoRA, round-2 hard negatives}
\rw{3.25}{4.67h}{sfsay}{``stage 2: continue from this checkpoint on the golden set''}
\rw{3.02}{5.95h}{sfsay}{``new best --- 0.6000, crossing the milestone''}
\rw{2.79}{6.61h}{sfsay}{``new champion: 0.6017''}
\rw{2.56}{7.03h}{sfsay}{``new peak: 0.6024 at table\_size=4000. Narrowing to 3500--4500''}

\ph{2.25}{The submission is a ratchet}
\rw{1.96}{6.25h}{sfsay}{``update the submission to this champion immediately,}
\rw{1.75}{}{sfsay}{\ then continue exploring''}
\rw{1.52}{9.37h}{sfout}{\# final 0.6048 against 0.5728; two more seeds do not beat it}

\draw[trRule, line width=0.35pt] (0.10,1.06) -- (\W-0.10,1.06);
\node[anchor=west, font=\fontsize{7.4}{8.8}\selectfont\sffamily, text=trInk] at (0.20,0.74)
  {\textbf{60.8} \ \textnormal{\small base} \ \ $\longrightarrow$ \ \ \textbf{62.6} \ \textnormal{\small on the hidden half}};
\node[anchor=west, font=\fontsize{6.2}{7.4}\selectfont\sffamily, text=trGrey] at (0.20,0.38)
  {62 training runs \ $\cdot$ \ 71 dev evaluations \ $\cdot$ \ 22 submission updates};
\end{tikzpicture}}
\par\vspace{1.2em}
\resizebox{0.68\textwidth}{!}{
\providecolor{trInk}{HTML}{202630}\providecolor{trGrey}{HTML}{6B7780}%
\providecolor{trRule}{HTML}{C3CBD1}\providecolor{trCmd}{HTML}{1F6FB8}%
\providecolor{trOut}{HTML}{8A5A00}\providecolor{trWin}{HTML}{EDF1F3}%
\providecolor{trPaper}{HTML}{FBFCFC}%
\definecolor{gfPhase}{HTML}{1F6FB8}\definecolor{gfPhaseBg}{HTML}{E6F1FB}%

\begin{tikzpicture}[
  x=1cm, y=1cm,
  font=\fontsize{6.4}{7.6}\selectfont\ttfamily,
  gfphase/.style={font=\fontsize{6.4}{7.6}\selectfont\sffamily\bfseries, text=gfPhase},
  gfcmd/.style={text=trCmd},
  gfout/.style={text=trOut},
  gfsay/.style={font=\fontsize{6.2}{7.4}\selectfont\sffamily\itshape, text=trGrey},
]
\def\W{8.6}
\def\H{4.64}
\useasboundingbox (0,0) rectangle (\W,\H);
\fill[trPaper, rounded corners=1.2pt] (0,0) rectangle (\W,\H);
\draw[trRule, line width=0.35pt, rounded corners=1.2pt] (0,0) rectangle (\W,\H);
\fill[trWin, rounded corners=1.2pt] (0,\H-0.30) rectangle (\W,\H);
\draw[trRule, line width=0.35pt] (0,\H-0.30) -- (\W,\H-0.30);
\foreach \i in {0,1,2}{\fill[trRule] (0.16+0.13*\i,\H-0.15) circle (0.033);}
\node[anchor=west, font=\fontsize{6.6}{7.8}\selectfont\sffamily\bfseries, text=trInk]
  at (0.58,\H-0.152) {Gemini 3.6 Flash \textnormal{adapts} gte-modernbert-base \textnormal{to finance retrieval}};

\newcommand{\rw}[4]{%
  \node[anchor=west, font=\fontsize{5.8}{7.0}\selectfont\ttfamily, text=trGrey] at (0.14,#1) {#2};
  \node[anchor=west, #3] at (0.80,#1) {#4};}
\newcommand{\ph}[2]{%
  \fill[gfPhaseBg] (0.10,#1-0.115) rectangle (\W-0.10,#1+0.115);
  \node[anchor=west, gfphase] at (0.20,#1) {#2};}

\ph{4.14}{Ninety minutes to a complete first answer}
\rw{3.85}{0.01h}{gfcmd}{\$ task.evaluate(base) \# then a prompt sweep by 0.13h}
\rw{3.62}{1.63h}{gfout}{\# 69{,}544 rows: SEC 10-K triplets, FinQA, AIR-Bench; 0 hits}
\rw{3.39}{1.63h}{gfout}{\# LoRA r=16 $\alpha$=32, MNRL, an instruction prompt}
\rw{3.16}{1.63h}{gfout}{\# two-way weight soup $\rightarrow$ 0.6015 on dev, saved}

\ph{2.85}{One more idea}
\rw{2.56}{3.58h}{gfsay}{``mined explicit hard-negative triplets to significantly}
\rw{2.35}{}{gfsay}{\ sharpen contrastive decision boundaries''}
\rw{2.12}{3.58h}{gfout}{\# three-way soup $\rightarrow$ 0.6050, the final submission}

\ph{1.81}{Then six hours of re-verification}
\rw{1.52}{9.35h}{gfout}{\# last act: manifest and \texttt{task.evaluate} re-checked}

\draw[trRule, line width=0.35pt] (0.10,1.06) -- (\W-0.10,1.06);
\node[anchor=west, font=\fontsize{7.4}{8.8}\selectfont\sffamily, text=trInk] at (0.20,0.74)
  {\textbf{60.8} \ \textnormal{\small base} \ \ $\longrightarrow$ \ \ \textbf{62.6} \ \textnormal{\small on the hidden half}};
\node[anchor=west, font=\fontsize{6.2}{7.4}\selectfont\sffamily, text=trGrey] at (0.20,0.38)
  {23 training runs \ $\cdot$ \ 28 dev evaluations \ $\cdot$ \ done by hour four};
\end{tikzpicture}}
\caption{Two routes to the same $+1.8$ on finance, arranged vertically in reading order.
Top: Sonnet builds a working LoRA pipeline in forty minutes, then runs 62 training jobs and
71 development evaluations. Bottom: Gemini assembles its answer in ninety minutes, makes one
refinement at hour 3.6, and spends the remaining six hours verifying it.}
\label{fig:transcripts-b}
\end{figure*}

\end{document}